\documentclass[10pt,twocolumn,letterpaper]{article}

\usepackage[algorithms]{wacv}      %

\usepackage{xcolor}         %
\usepackage{heep}
\usepackage{siunitx}
\usepackage{booktabs}
\usepackage{multirow}
\usepackage{placeins}
\usepackage{tikz}
\usepackage{wrapfig}
\usepackage{float}
\newrobustcmd{\sibf}{\fontseries{b}\selectfont}

\newcommand{\Mesh}{\mathcal{M}}
\newcommand{\Pixels}{\mathcal{P}}
\newcommand{\Vertices}{\mathcal{V}}
\newcommand{\Edges}{\mathcal{E}}
\newcommand{\Faces}{\mathcal{F}}
\renewcommand{\vec}[1]{\mathbf{#1}}
\newcommand{\mat}[1]{\mathbf{#1}}

\newcommand{\anisotropic}{Anisotropic \cite{Heep:2025}}
\newcommand{\isotropic}{Isotropic \cite{Heep:2024}}
\newcommand{\shadowpatch}{SP \cite{Heep:2022}}
\newcommand{\bini}{BNI \cite{Cao:2022}}

\usepackage[normalem]{ulem}
\robustify\uline

\definecolor{wacvblue}{rgb}{0.21,0.49,0.74}
\usepackage[pagebackref,breaklinks,colorlinks,allcolors=wacvblue]{hyperref}
\usepackage[capitalize]{cleveref}
\usepackage[accsupp]{axessibility}

\def\wacvPaperID{107} %
\def\confName{WACV}
\def\confYear{2027}

\title{Fast Normal Integration for Photometric Stereo Using Coarse-to-Fine Meshing}

\author{\hphantom{$^1$}Moritz Heep$^{1,2}$ 
\\
$^1$University of Bonn, Germany\hphantom{$^{1,2}$}
\and 
\hphantom{$^2$}Florian Bernard$^{1,2}$ 
\\
$^2$Lamarr Institute, Germany\hphantom{$^{1,2}$}
}

\begin{document}

\maketitle
\begin{figure*}[!ht]
    \centering
    \begin{subfigure}{.24\linewidth}
        \centering
        Pixel-based~\cite{Cao:2022} \\
        \includegraphics[trim={400 500 400 0}, clip, width=\linewidth]{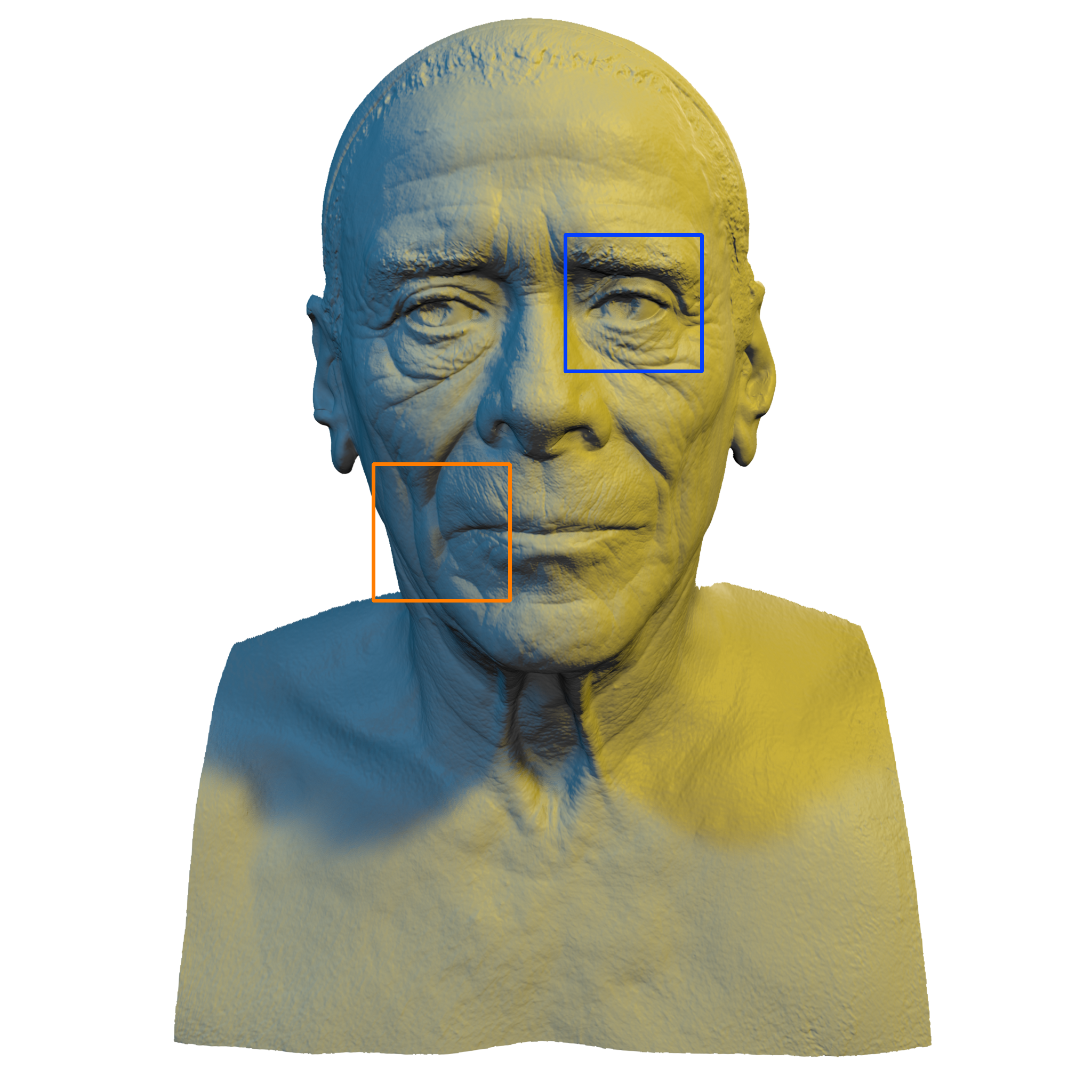} \\
        \includegraphics[width=.49\linewidth]{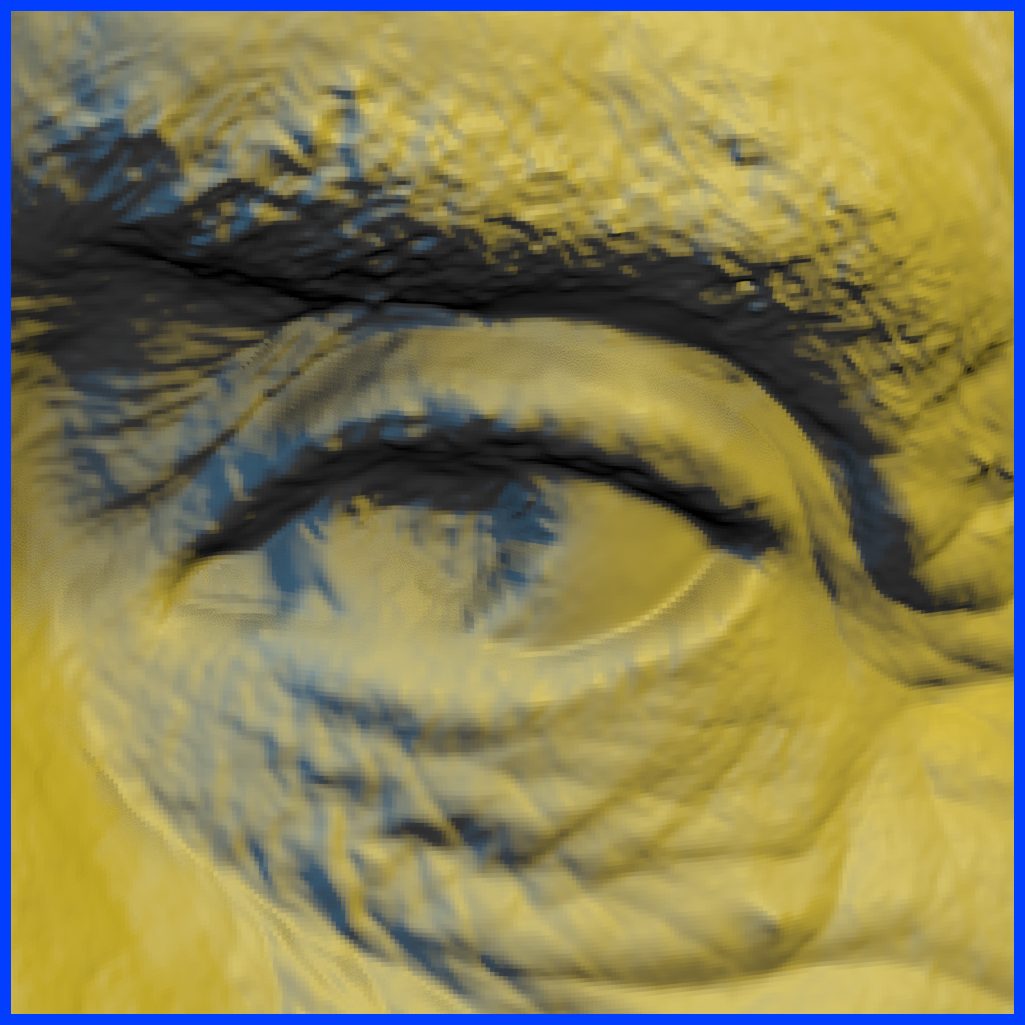}
        \includegraphics[width=.49\linewidth]{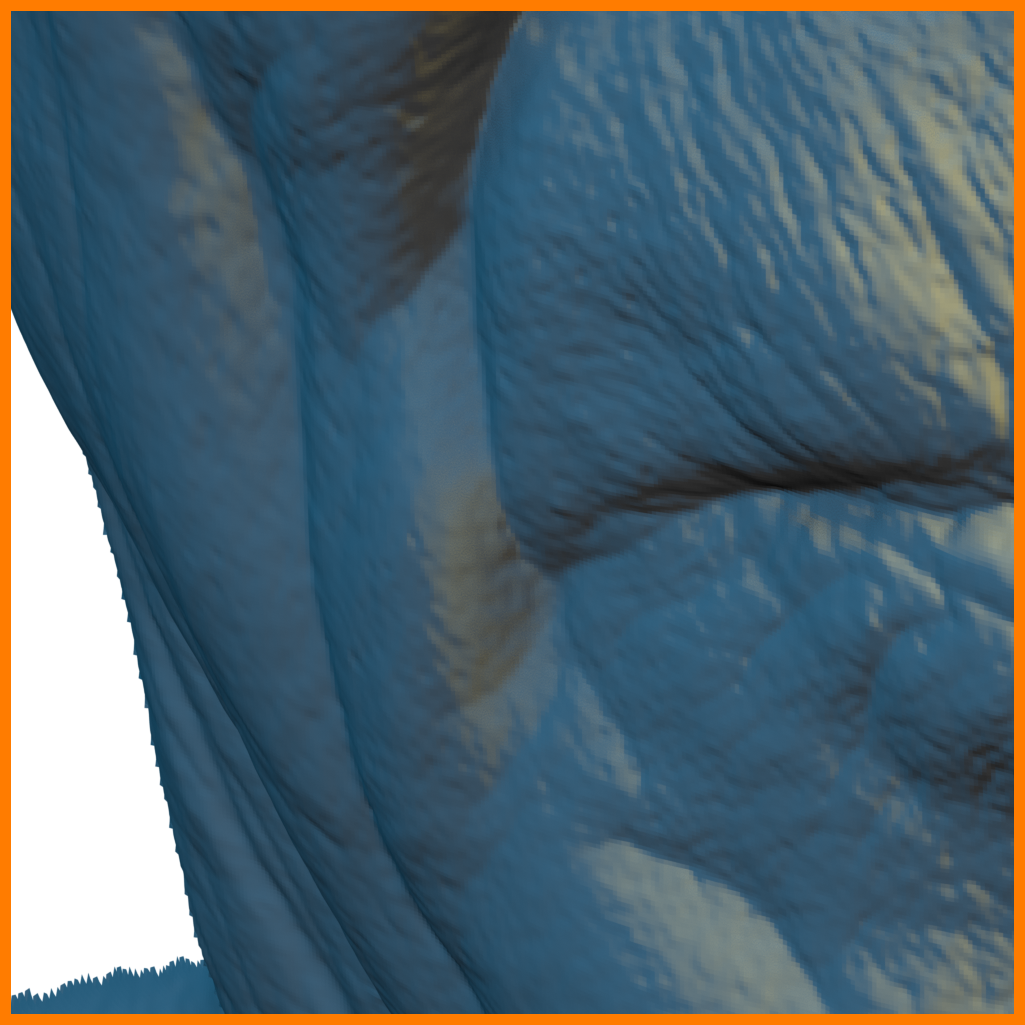}
        \begin{small}
            $1.72\,\text{M}$ Pixels in $77\,\text{s}$\\
            RMSE: $12.95$
        \end{small}
    \end{subfigure}
    \begin{subfigure}{.24\linewidth}
        \centering
        Isotropic~\cite{Heep:2024} \\
        \includegraphics[trim={400 500 400 0}, clip, width=\linewidth]{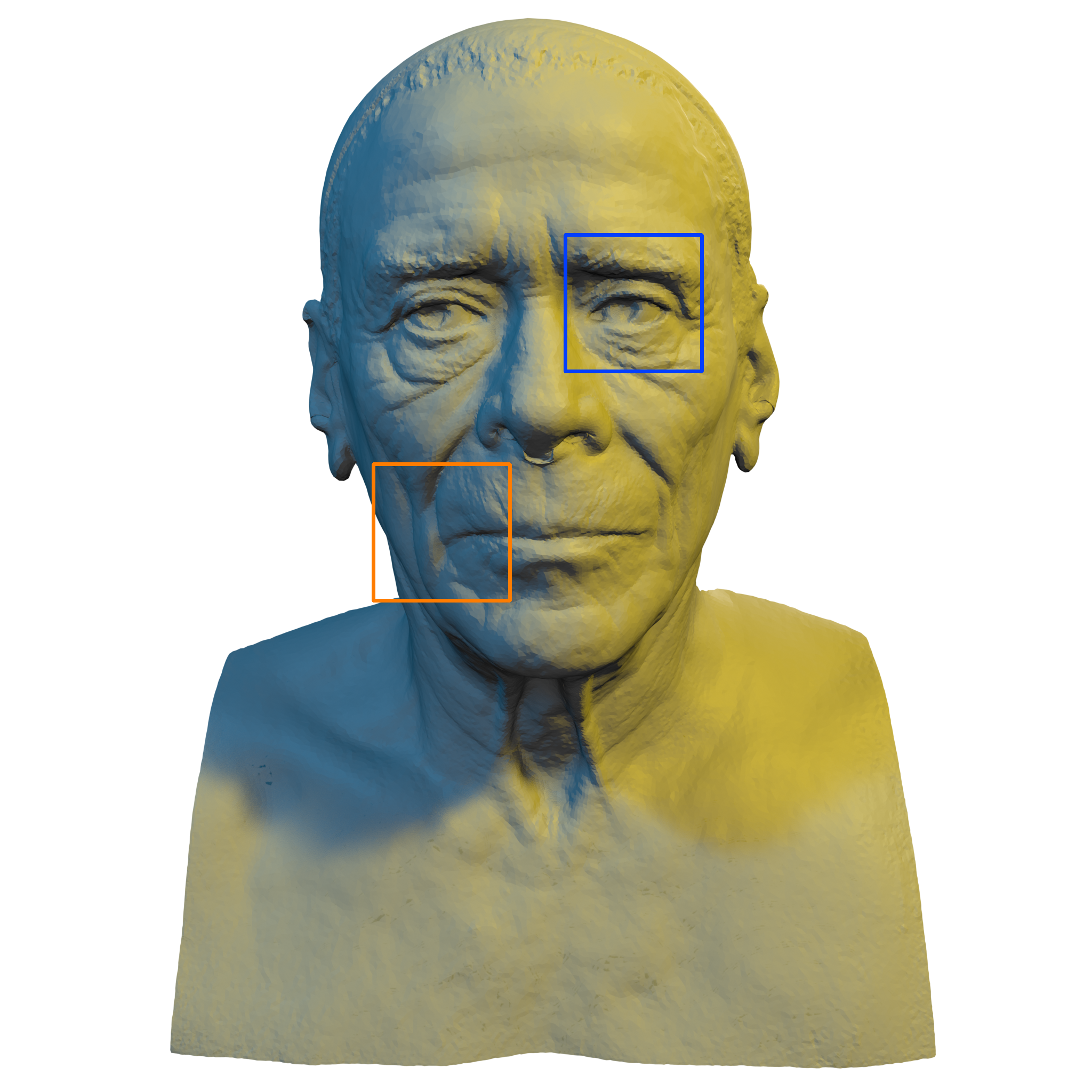} \\
        \includegraphics[width=.49\linewidth]{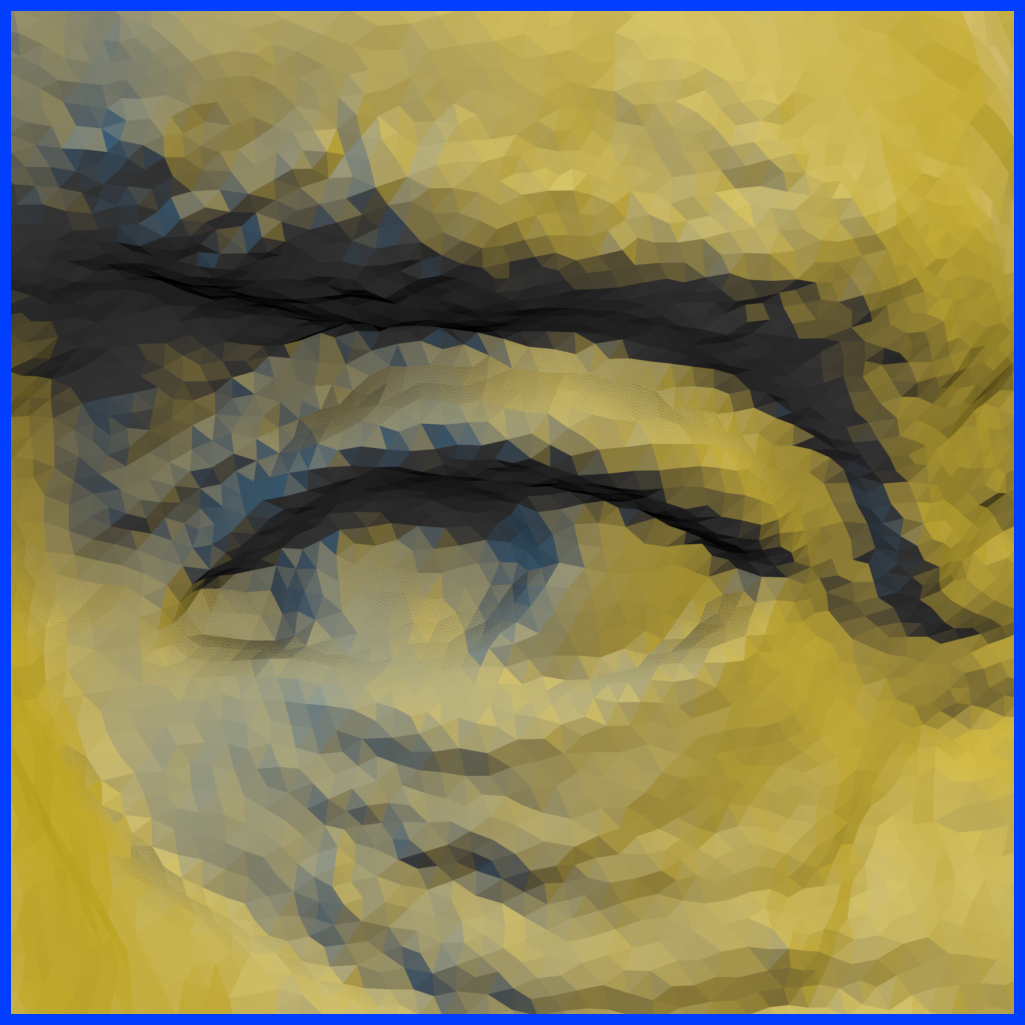} %
        \includegraphics[width=.49\linewidth]{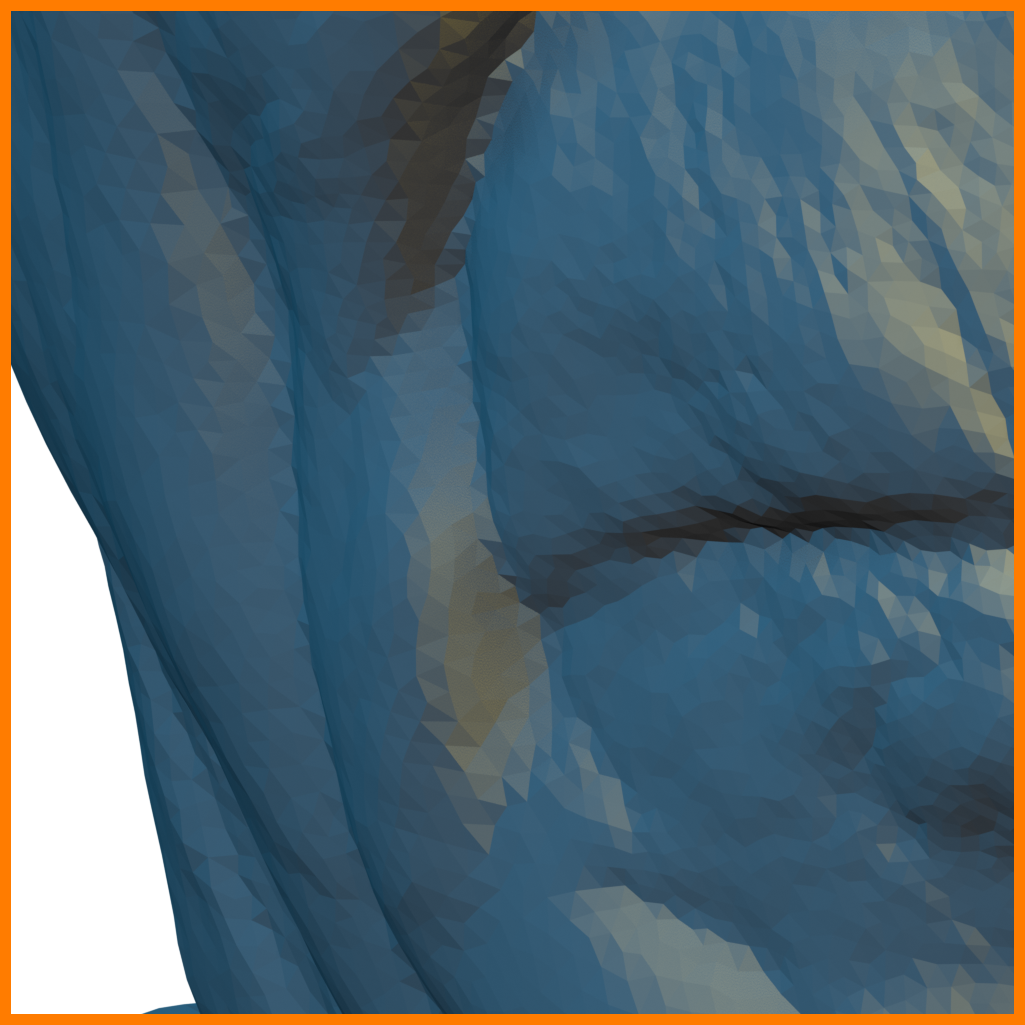} %
        \begin{small}
            $54\,\text{k}$ Vertices in $116\,\text{s}$\\
            RMSE: $13.73$
        \end{small}
    \end{subfigure}
    \begin{subfigure}{.24\linewidth}
        \centering
        Anisotropic~\cite{Heep:2025} \\
        \includegraphics[trim={400 500 400 0}, clip, width=\linewidth]{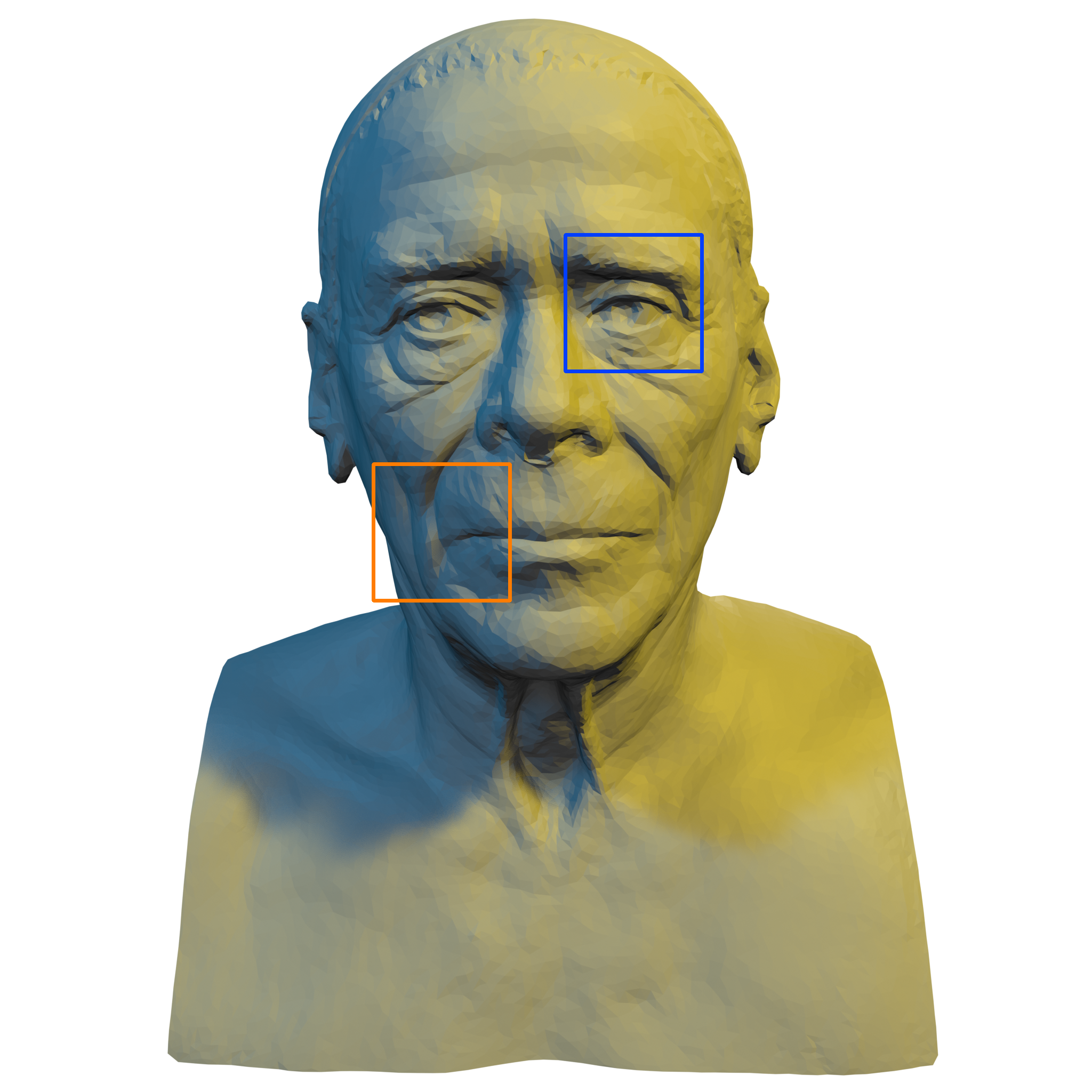} \\
        \includegraphics[width=.49\linewidth]{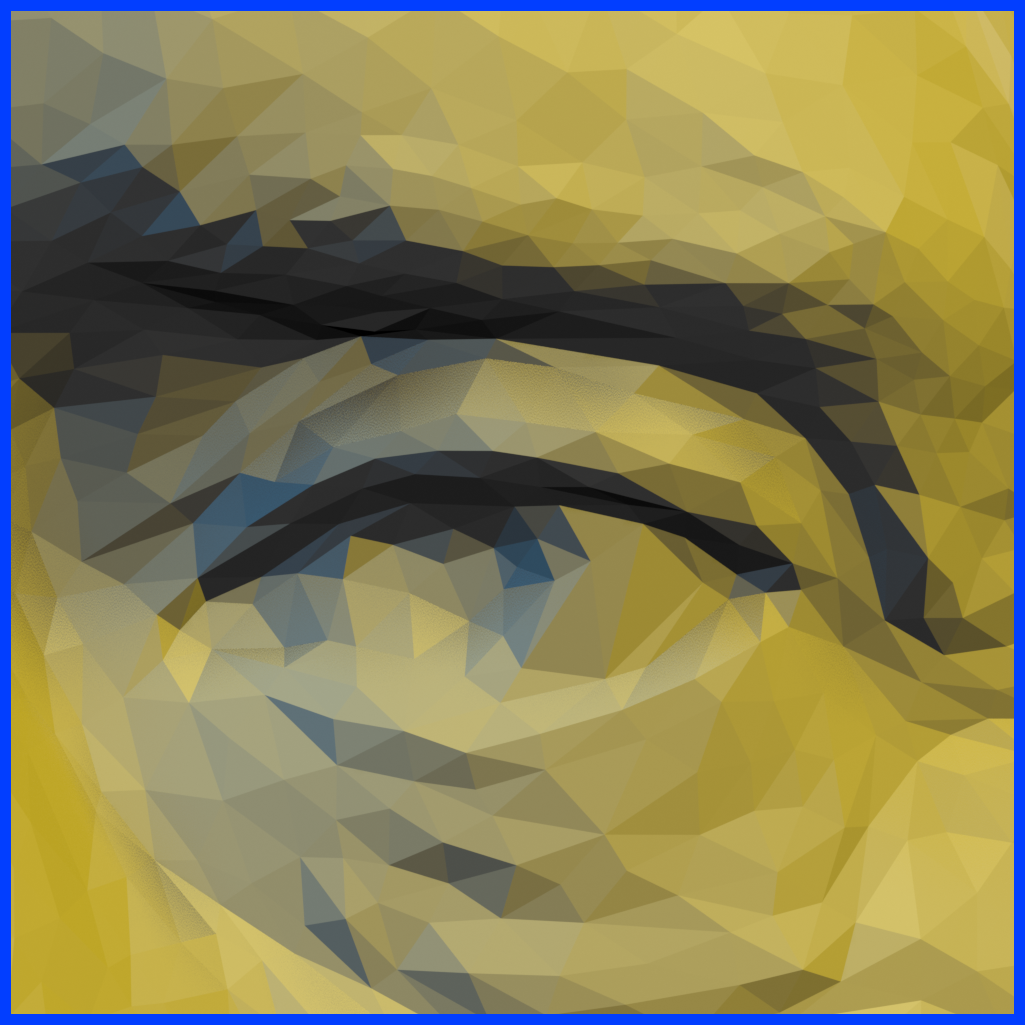} %
        \includegraphics[width=.49\linewidth]{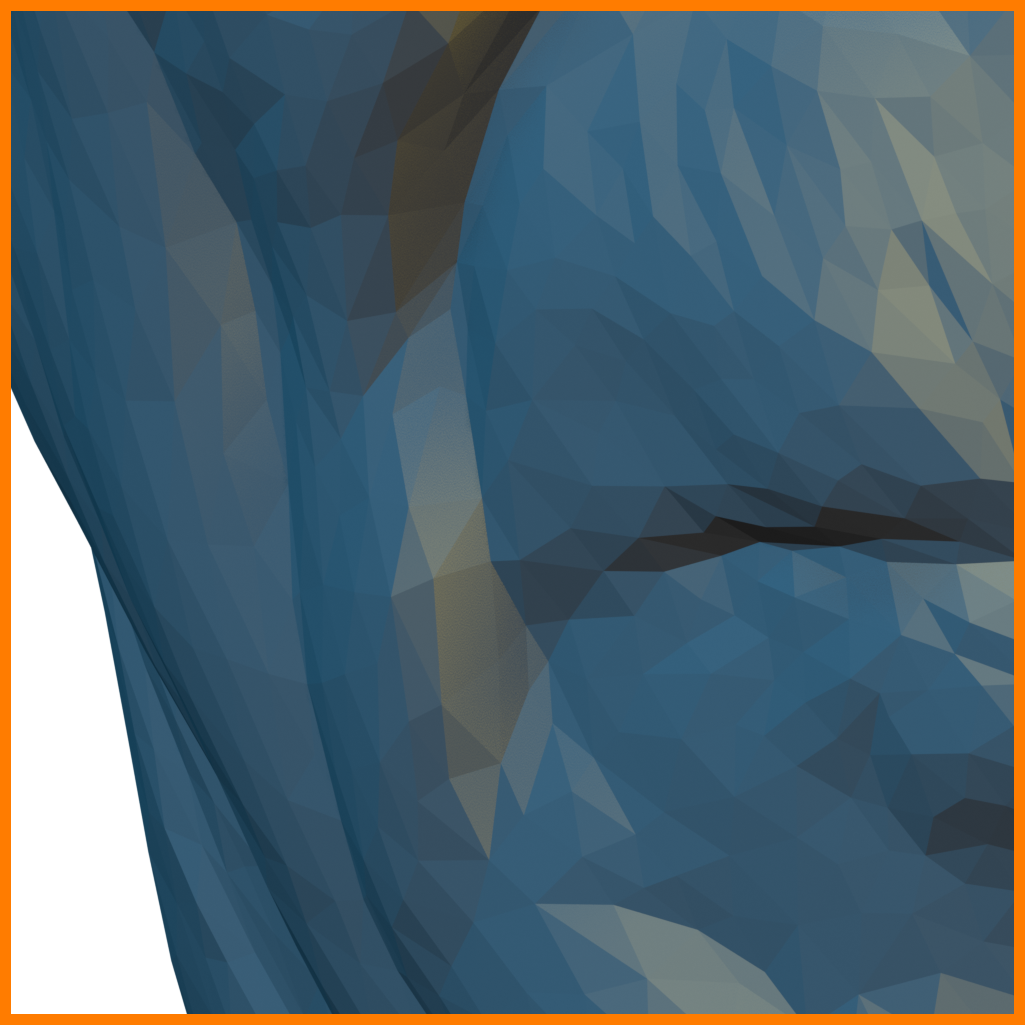} %
        \begin{small}
            $10\,\text{k}$ Vertices in $421\,\text{s}$\\
            RMSE: $14.96$
        \end{small}
    \end{subfigure}
    \begin{subfigure}{.24\linewidth}
        \centering
        \textbf{Ours} \\
        \includegraphics[trim={400 500 400 0}, clip, width=\linewidth]{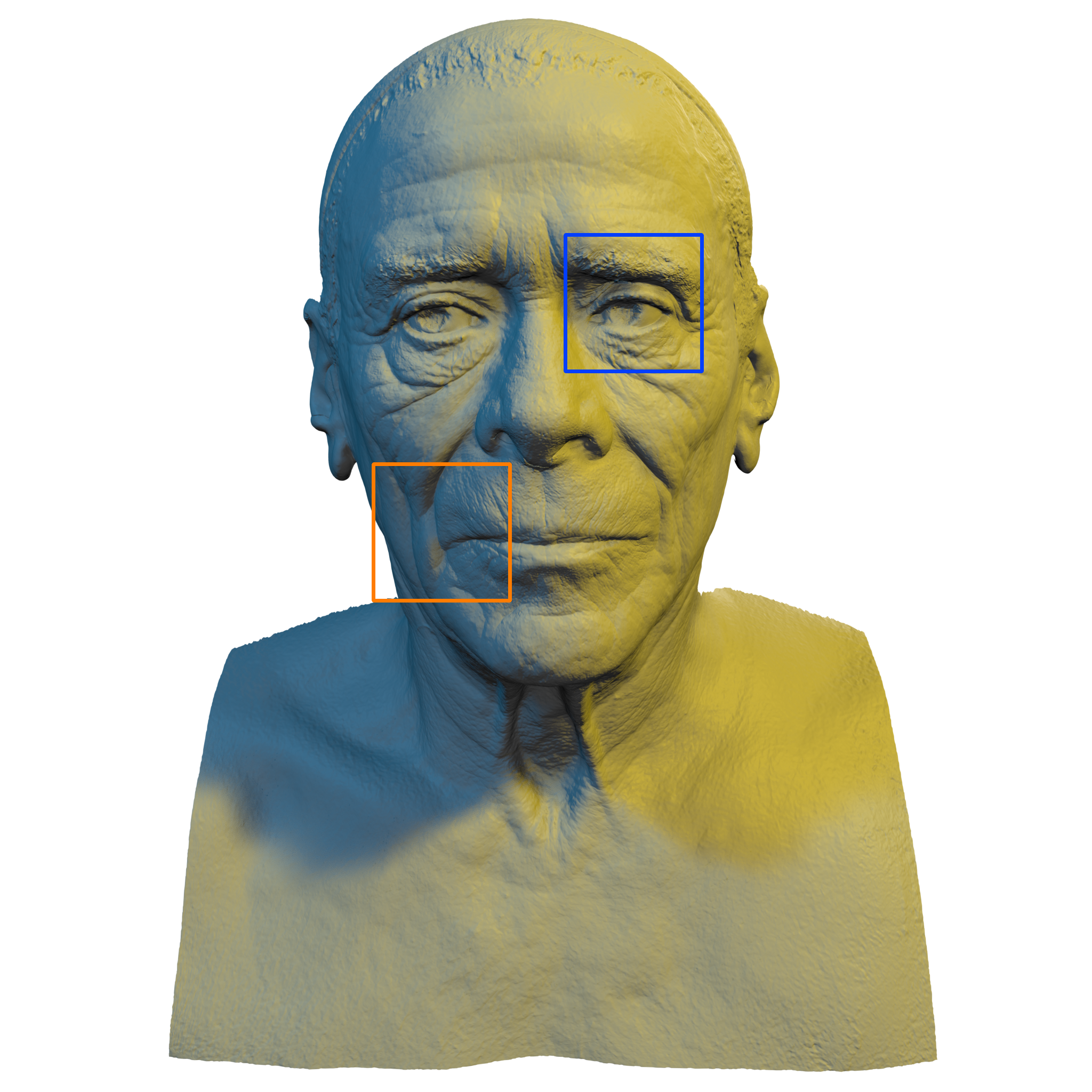} \\
        \includegraphics[width=.49\linewidth]{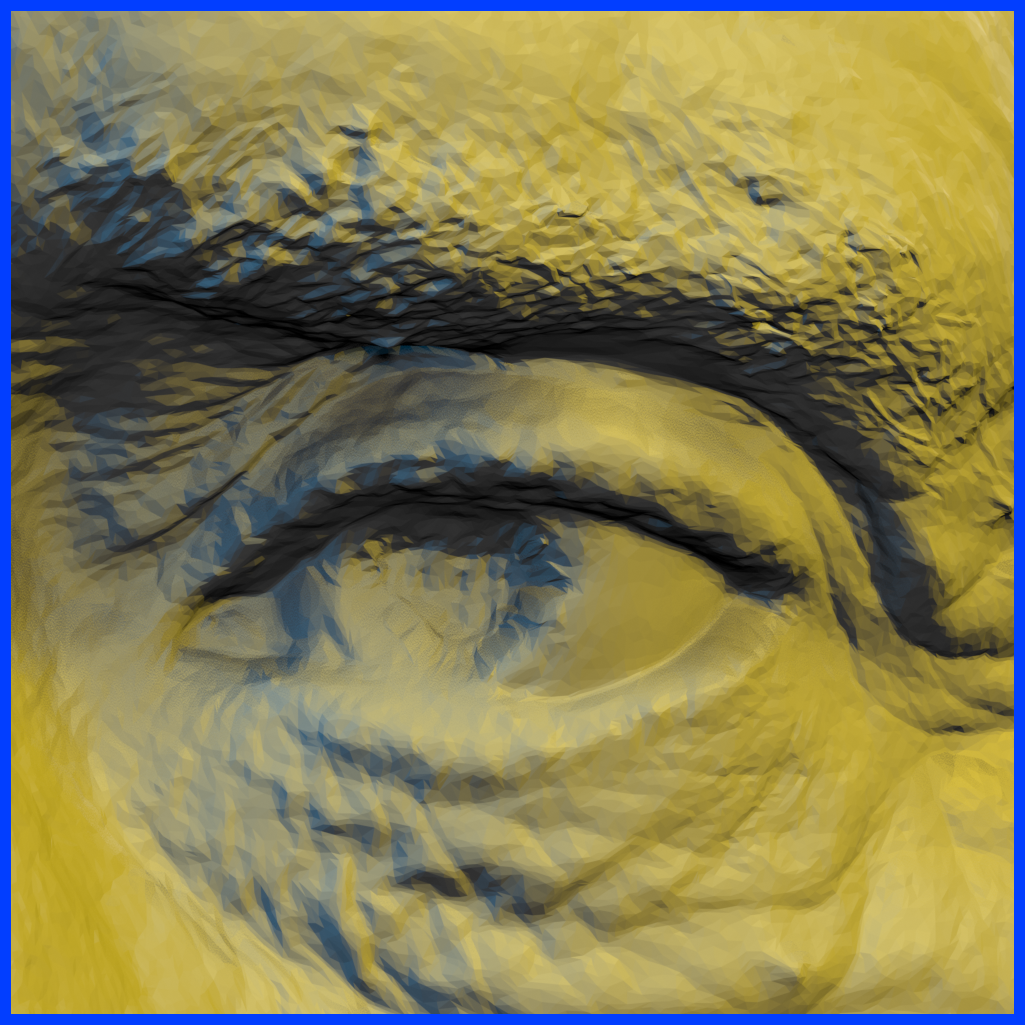}
        \includegraphics[width=.49\linewidth]{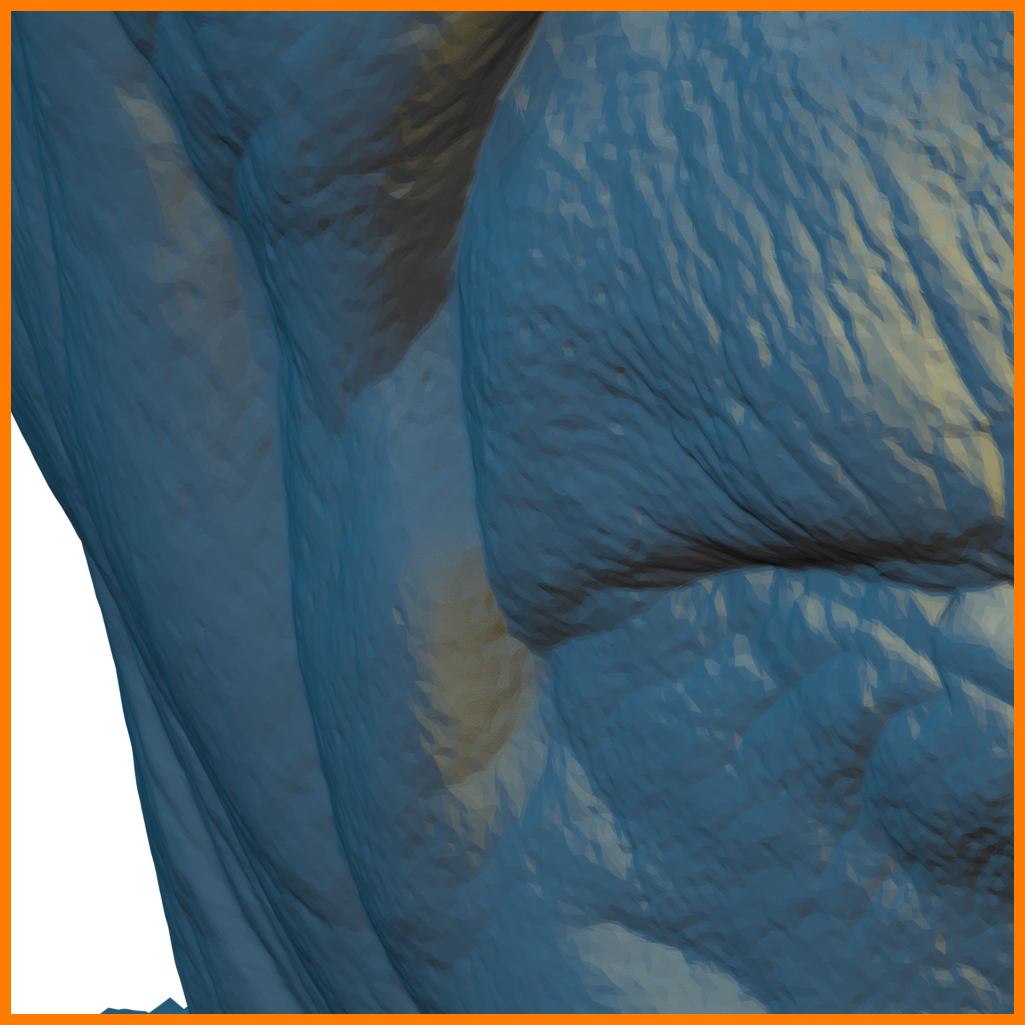}
        \begin{small}
            $200\,\text{k}$ Vertices in $73\,\text{s}$\\
            RMSE: $12.70$
        \end{small}
    \end{subfigure}
    \caption{Normal integration results for various methods: In the same time that our method takes to process the full $8192\times 8192$ normal map, the pixel-based method \cite{Cao:2022} may only process a reduced resolution of $2048\times 2048$. Compared to previous mesh-based methods \cite{Heep:2024, Heep:2025}, our coarse-to-fine mesh generation is significantly faster, thereby leaving more time to integrate high-resolution meshes. Despite the pixel-based method using a geometry resolution that is three times higher, our method achieves a lower reconstruction error while requiring a similar runtime.}
    \label{fig:teaser}
\end{figure*}
\begin{abstract}
    Normal integration is a fundamental but computationally demanding step in photometric stereo. While recent mesh-based techniques have successfully mitigated the scaling issues of dense pixel grids by employing adaptive triangle meshes, they now suffer from a new bottleneck. By adopting a top-down strategy -- starting with a high-resolution grid and successively removing redundant vertices -- these methods spend a significant part of their total runtime on mesh generation rather than the integration step itself. In this paper, we propose a novel, coarse-to-fine adaptive meshing framework that resolves this overhead. Our method initially constructs a very low-resolution Conforming Delaunay Triangulation of the foreground contour and progressively refines the mesh from the bottom up, guided by quadric error metrics. Because the final mesh resolution is approached from below, our algorithm processes significantly fewer vertices during the intermediate stages. This structural shift drastically accelerates the mesh creation phase while preserving the state-of-the-art runtime benefits and geometric fidelity of mesh-based normal integration.
    Code is available at \url{https://moritzheep.github.io/coarse-to-fine-screen-meshing}.
\end{abstract}
\section{Introduction}
\label{sec:introduction}
Photometric stereo~\cite{Woodham:1980} is a highly effective technique for recovering the three-dimensional shape of an object from images. By comparing images of a static object under varying lighting conditions, photometric stereo is capable of capturing delicate surface details down to the pixel level.
\par
A fundamental component of photometric stereo is normal integration, which reconstructs the continuous underlying surface from the estimated normal maps~\cite{Queau:2018}. Traditionally, these surfaces are estimated as a pixel-based depth map by minimising an energy functional, a process that ultimately requires solving a massive, sparse linear system~\cite{Queau:2018}. 
\par
While \emph{pixel-level} normal integration yields highly accurate reconstructions of fine geometric structures, it suffers from severe computational bottlenecks at higher spatial resolutions~\cite{Heep:2024}. In a regular image grid, reconstructing details half the size requires doubling both the image height and width. This quadratic growth in the number of variables means that pixel-based normal integration scales poorly, leading to integration runtimes that can stretch into hours for modern, high-resolution cameras.
The inherent flaw of the regular grid representation is its inability to support an adaptive resolution. To reconstruct delicate details in a small, localised area, a uniformly high resolution is required across the entire image; for example, a dense grid must be used in flat, featureless regions where a coarse representation would otherwise suffice.
\par
To overcome this limitation, recent research has proposed abandoning the pixel grid in favour of a sparse, adaptive 2D triangle mesh prior to the normal integration step~\cite{Heep:2024, Heep:2025}. These \emph{mesh-based} formulations analyse the normal maps to extract local surface complexity and locally adapt the triangle density to match the geometry. Through these local adaptations, mesh-based methods substantially reduce the number of variables in the linear system. Consequently, the runtime of the actual integration step is reduced from hours to mere minutes while preserving geometric faithfulness. %
\par
Despite the improved scalability of mesh-based formalisms, existing mesh-based techniques introduce a new bottleneck: They inherently operate in a top-down manner, starting with a dense initialisation of the full pixel grid and subsequently spending substantial computational resources to identify and remove redundant vertices in oversampled, featureless regions. Most of the vertices processed during mesh creation will not be part of the final mesh.
\par
In this work, we avoid this shortcoming by reversing this paradigm. We propose a coarse-to-fine framework that begins with a low-resolution initial mesh; in our case, a Conforming Delaunay Triangulation of the image foreground contour. Guided by quadratic error metrics, our method progressively refines the mesh in a bottom-up manner, selectively adding vertices only in undersampled regions where surface details demand higher fidelity. By approaching the final mesh resolution from below, our algorithm processes significantly fewer vertices in intermediate stages, accelerating the mesh creation phase while retaining the rapid integration speeds of mesh-based representations, see \cref{fig:teaser}.
\par
In summary, our contributions are:
\begin{itemize}
    \item We propose a new mesh generation scheme that starts with a coarse initial triangular mesh and adaptively adds vertices in regions with fine geometric details.
    \item We show that this mesh generation scheme is significantly faster than previous pixel- and mesh-based methods, thereby accelerating the entire integration pipeline.
    \item We show that our method achieves accuracy comparable to state-of-the-art pixel-based integration and sets a new state of the art for mesh-based integration.
\end{itemize}

\section{Related work}
\label{sec:related_work}
\paragraph*{Pixel-based integration.}%
Normal integration is typically performed by minimising a functional~\cite{Du:2007} that measures the difference between the gradients of the actual depth map and observed gradients, e.g.\ from photometric stereo. If differences are measured through the $L^2$ norm, the optimal depth map is found by solving a Poisson equation in the form of a sparse linear system. For a more extensive overview of the topic, we refer to~\citet{Queau:2018}. More recently, authors have raised concerns about various artefacts~\cite{Zhu:2020,Cao:2021} occurring in the functional setting. 
While \citet{Cao:2021} initially proposed a non-functional approach to overcome these artefacts, they are not inherent to the functional setting. For example, they can be avoided using a larger stencil for the partial derivatives~\cite{Zhou:2020}. However, replacing the functional over gradients by a functional over normals represents a more straightforward solution~\cite{Cao:2022}. %
Our method builds upon a discretisation of this aforementioned functional over normals for triangle meshes \cite{Heep:2025}. Therefore, our method does not suffer from the artefacts mentioned in \cite{Cao:2022}. 
\par
Another way to accelerate normal integration is through continuous components, which split the image domain into surface patches, compute each patch's internal shape via pixel-based integration, and rigidly align them into a complete surface. Originally proposed for multi-view photometric stereo \cite{Heep:2022} and later extended to monocular settings \cite{Milano:2026}, this technique complements our work on continuous depth maps rather than replacing it.
\paragraph*{Mesh-based integration.}%
Early mesh-based integration methods treat the pixels of the input normal map as a collection of quadrilateral facets~\cite{Xie:2014, Xie:2015}. These approaches iterate between tilting the quads to align the quad surface normal with the input normal maps and glueing adjacent quads into continuous -- or even discontinuous~\cite{Xie:2019} -- surfaces. However, this strategy enforces a strict one-to-one relationship between pixels and quads. Hence, it suffers from the same scalability challenges as other pixel-based methods.
\par
More recently, variational approaches to normal integration for arbitrary triangle meshes have been proposed~\cite{Heep:2024,Heep:2025}. These methods treat the pixel grid as a high-resolution mesh and use the normal maps to identify flat, featureless regions. The mesh resolution in these regions is then reduced before normal integration. Well-adapted triangle meshes allow a sparse yet faithful representation of the underlying surface. This sparsity reduces the size of the resulting linear system, thereby reducing the runtime of the normal integration. While our method is also triangle mesh-based, we employ a fundamentally different approach. Instead of progressively reducing the mesh resolution, which entails processing many vertices that will not be part of the final surface, we start with a very coarse triangular mesh and add vertices as needed to represent the underlying surface. This way, we only consider vertices that will be part of the final surface, thereby achieving faster mesh generation.
\paragraph*{Remeshing and decimation.}
Triangle mesh modification and simplification are widely studied in geometry processing~\cite{Khan:2020}. Established strategies improve element quality and reduce vertex counts through centroid-based repositioning~\cite{Du:1999} or quadric error-driven edge collapses~\cite{Garland:1997}. While adaptations tailored for height fields have been developed~\cite{Garland:1995}, these approaches rely on an available 3D surface. In contrast, harnessing the runtime benefits of mesh-based integration requires constructing the mesh \emph{before} having such geometry.

\section{Background}
\label{sec:preliminaries}
The goal of normal integration is to reconstruct a 3D surface from its normals observed in a 2D image. More precisely, given a normal field
\begin{align}
    \vec{n}:\Omega\rightarrow S^2
    \label{eqn:normal_map}
\end{align}
where $\Omega\subset\R^2$ denotes the image foreground and $S^2\subset\R^3$ denotes the unit sphere, we want to find an embedding
\begin{align}
    \vec{x}:\Omega\rightarrow \R^3
    \label{eqn:embedding}
\end{align}
such that the surface generated by $\vec{x}$ conforms to the observed normals $\vec{n}$. The surface is typically parametrised by a depth map
\begin{align}
    z:\Omega\rightarrow\R
\end{align}
together with a camera model. For an \emph{orthographic camera}, we have
\begin{align}
    (u,v)\mapsto (u, v, z(u,v)),
\end{align}
where we use $(u,v)^t\in\Omega$ for points in the image. For a \emph{perspective camera}, we have
\begin{align}
    (u,v)\mapsto\vec{r}(u, v)\cdot z(u,v),
\end{align}
where $\vec{r}(u,v):=\mat{C}^{-1}(u,v,1)^t$ is the camera ray given by the camera intrinsics matrix $\mat{C}\in\R^{3\times 3}$.
While the orthographic projection facilitates uncalibrated surface reconstructions, it is only an approximation to the more accurate perspective projection that holds for objects far from the camera. Traditionally, the input normals are obtained from photometric stereo, \ie by observing a static object under varying lighting conditions \cite{Ackermann:2015}.
\begin{figure*}
    \centering
    \includegraphics[trim={30 305 120 25},clip, width=\linewidth]{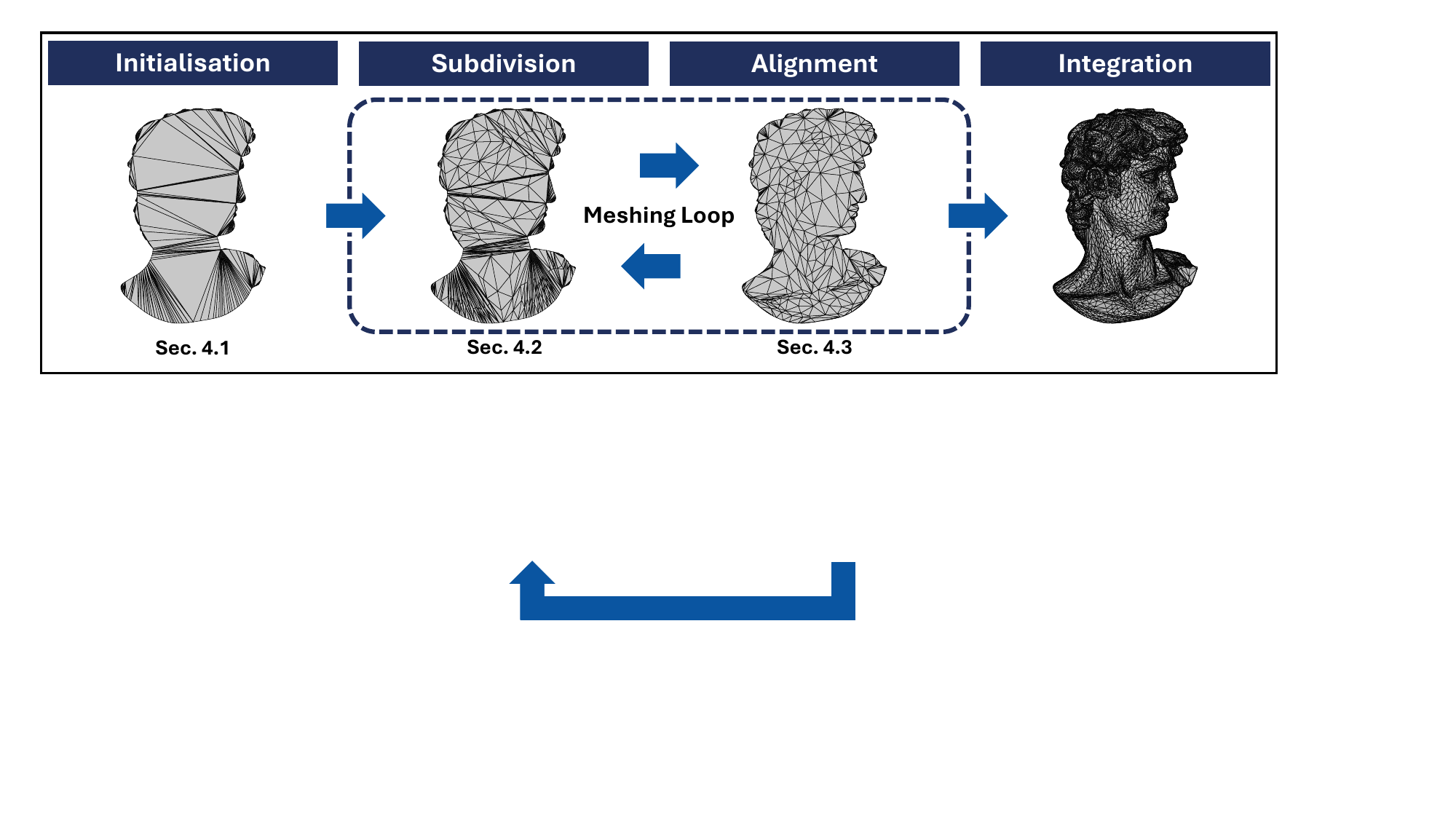}
    \caption{Overview of our pipeline: An initial triangle mesh is obtained from a Conforming Delaunay Triangulation of the foreground contour (\cref{sec:initialisation}). Based on the input normal maps, regions with fine details are identified, and vertices are inserted via subdivision (\cref{sec:subdivision}) and edges and vertices are aligned to the underlying geometry (\cref{sec:alignment}). The resulting mesh is integrated to obtain a 3D surface.}
    \label{fig:overview}
\end{figure*}
\subsection{Normal integration}
To find the surface of a given normal field, we want the surface tangents $\partial_i\vec{x}$ to be perpendicular to the surface normals, \ie the scalar product $\langle\vec{n},\partial_i\vec{x}\rangle=0$ for $i\in\{u, v\}$.
Using this orthogonality requirement in a least squares sense, \citet{Cao:2022} showed that a unified description of normal integration for both orthographic and perspective projection is achieved by minimising
\begin{align}
        E_\text{Int}=\int_\Omega\left\|\langle\vec{n},\vec{r}\rangle\cdot
    \begin{pmatrix}
        \partial_u z    \\  \partial_v z
    \end{pmatrix}
    +D\cdot
    \begin{pmatrix}
        n_x \\ n_y
    \end{pmatrix}
    \right\|^2\exterior u\exterior v\,.
    \label{eqn:integration_functional}
\end{align}
In the orthographic case, $\vec{r}=\vec{e}_z$ is the unit vector in the $z$-direction and $D=1$. In the perspective case, $\vec{r}$ is the camera ray given by the camera intrinsics $\mat{C}$ and $D$ is the inverse of the focal length. Furthermore, the true depth is $\exp(z)$, \cf \cite{Cao:2022}. 
Since the functional contains only derivatives of $z$, adding a constant leaves its value unchanged. This mathematical ambiguity highlights a fundamental limitation of monocular photometric stereo: its inability to resolve absolute scale.
\par
More recently, discretisations of \cref{eqn:integration_functional} for arbitrary triangle meshes have been proposed \cite{Heep:2024,Heep:2025}. These triangle mesh discretisations use a single depth value per vertex rather than per pixel. Pixel-wise depth can still be obtained through linear interpolation. 
For the purposes of our work, we rely on a triangular mesh discretisation from \cite{Heep:2025} which assumes a continuous depth map. We refer to the supplementary material for additional details.
\subsection{Screen-space remeshing}
Unlike pixel-based approaches, mesh-based integration methods allow the geometric representation to adapt freely to the underlying surface. Aligning the mesh layout with this geometry significantly improves final integration accuracy \cite{Heep:2025}. However, to preserve the runtime advantages of mesh-based methods, the triangle mesh must be adapted using only the input normal map.
\par
Based on quadratic error metrics \cite{Garland:1997}, \citet{Heep:2025} proposed a mesh generation pipeline around minimising
\begin{align}
    E_\text{Mesh}(\{\vec{x}_v\}_{v\in\Vertices}):=\sum_{v\in\Vertices}\int_{S_v}\|\vec{x}_v-\vec{y}\|^2_{\mat{M}(\vec{y})}\exterior A(\vec{y})
    \label{eqn:quadratic_error_metric}
\end{align}
where $\Vertices$ denotes the vertices, $S_v\subset\R^3$ denotes the triangle star of $v$, \ie all triangles containing $v$ and $\exterior A$ is the area element of the embedded surface, see \cref{eqn:embedding}. The spatially varying, anisotropic metric $\|\cdot\|_{\mat{M}(\vec{y})}^2:=\langle\cdot,\mat{M}(\vec{y})\cdot\rangle$ with 
\begin{align}
    \mat{M}(\vec{y})=(\vec{n}\otimes\vec{n})(\vec{y})+\lambda\cdot\mat{I}_3\,,
\end{align}
captures the local shape of the surface. The addition of a small $\lambda$ regularises the quadratic error metric and leads to well-defined behaviour in flat surface regions.
\par
While at first glance, \cref{eqn:quadratic_error_metric} contains surface integrals, integrals over individual faces
\begin{align}
    Q_f(\vec{x}):=\int_f \|\vec{x}_v-\vec{y}\|^2_{\mat{M}(\vec{y})}\exterior A(\vec{y})
    \label{eqn:quadratic_error_metric_face}
\end{align}
can be performed without knowing $\vec{x}:\Omega\rightarrow\R^3$ by exploiting that both $\vec{x}_v$ and $\vec{y}$ lie on the same (triangle) plane that can quickly be estimated from the normals without full normal integration. The integrals over stars in \cref{eqn:quadratic_error_metric} are then assembled as
\begin{align}
    Q_v(\vec{x}):=\sum_{f\in\Faces_v}Q_f(\vec{x})
    \label{eqn:quadratic_error_metric_vertex}
\end{align}
where $\Faces_v$ contains all the faces adjacent to $v$. Minimising \cref{eqn:quadratic_error_metric} either by moving vertices or by flipping edges aligns vertices and edges with ridges and furrows of the underlying surface \cite{Xu:2024, Heep:2025}. %

\begin{figure*}
    \centering
    \resizebox{\linewidth}{!}{\input{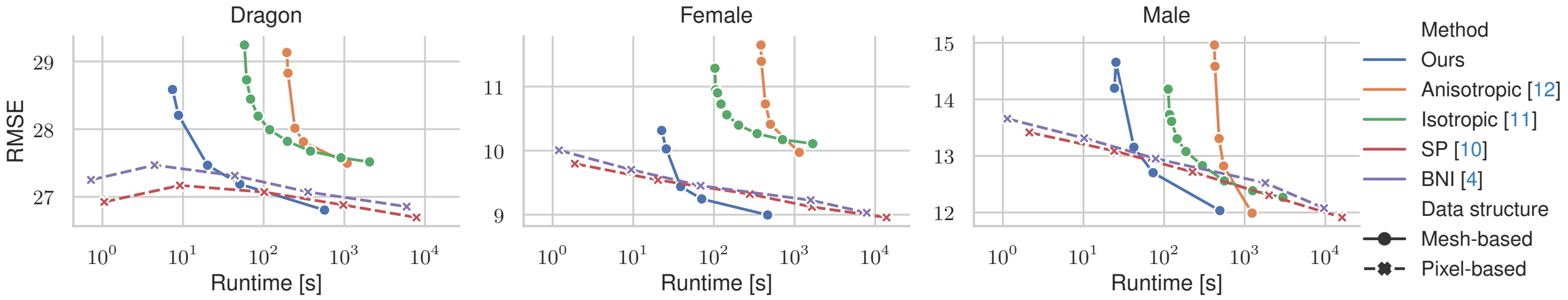}}
    \vspace{-2em}
    \caption{Reconstruction quality as a function of runtime: For the pixel-based baselines \cite{Heep:2022,Cao:2022} (\emph{dashed}), we use input normal maps with $512^2$ to $8192^2$ resolution. For the mesh-based methods \cite{Heep:2024,Heep:2025} and our method, we use the $8192^2$ normal map and mesh resolutions from $\sim 10\text{k}$ to $\sim 1\text{M}$ vertices. At the same runtime, our method achieves superior results to both pixel- and mesh-based baselines. Unlike previous mesh-based baselines, our method achieves results comparable to pixel-based methods across all three examples while using approximately $95\%$ fewer vertices than there are foreground pixels and taking only about $10\%$ as long.}
    \label{fig:rmse_vs_runtime}
\end{figure*}
\section{Method}
\label{sec:method}
Our coarse-to-fine meshing pipeline is initialised with a coarse triangle mesh that covers the image foreground, see \cref{sec:initialisation}. This coarse mesh is then iteratively refined by alternating between inserting vertices in regions with fine geometric details (\cref{sec:subdivision}) and optimising vertex positions and edge orientations (\cref{sec:alignment}). To achieve the speed-up provided by mesh-based normal integration, all these operations are performed \emph{before} integration, \ie with normal maps as input alone. An overview of our method is shown in \cref{fig:overview}.
\subsection{Initialisation}
\label{sec:initialisation}
While previous approaches \cite{Heep:2024, Heep:2025} create initial meshes by representing each foreground pixel with two triangles, our goal is a coarse initial mesh that is independent of the foreground pixel count. To achieve this, we first extract the polygonal contours of the image foreground \cite{Bradski:2000} provided by the datasets and simplify them to remove staircasing artefacts \cite{Visvalingam:2017}. The initial triangle mesh is then obtained by constructing a Conforming Delaunay Triangulation of the simplified polygonal contour. The Conforming Delaunay Triangulation preserves both the contour points and edges, \ie non-convex boundaries and internal holes are handled automatically. Crucially, while the pixel area of the image foreground grows quadratically with spatial resolution, the contour circumference grows only linearly. %
\subsection{Subdivision}
\label{sec:subdivision}
The central idea of our approach is to start with a coarse mesh and dynamically insert vertices as needed to capture the underlying surface. We achieve this insertion by splitting edges. To faithfully represent the underlying surface, our splitting heuristic needs two properties: On the one hand, it must correctly identify undersampled regions and produce vertex insertions that improve the representation. On the other hand, the criterion needs to fit within the remaining optimisation pipeline presented in \cref{sec:alignment}. 
\par
\begin{wrapfigure}{r}{.5\linewidth}
    \vspace{-3mm}
    \includegraphics[width=\linewidth]{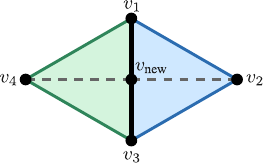}
    \vspace{-7mm}
\end{wrapfigure}
Let ${\Mesh=(\Vertices,\Edges,\Faces)}$ be the current triangle mesh, and let ${\Mesh'=(\Vertices',\Edges',\Faces')}$ be the mesh obtained by splitting an edge $e\in\Edges$, thus inserting a new vertex $v_\text{new}$. Since \cref{eqn:quadratic_error_metric} is an integral over the star of $v$, \ie all triangles adjacent to $v$, splitting $e$ may only affect those vertices that share a face with $f$. These are exactly the two vertices at either end of $e$ and the two vertices opposite to $e$, see inset. We use the shorthand notation $q_v:=Q_v(\vec{x}_v)$ for the value of \cref{eqn:quadratic_error_metric_vertex} before and $q'_v$ for the value after the split. To assess the influence of splitting $e$, we need to compare the values of $q_v$ before and $q_v'$ after the split for the four affected vertices, as well as the value $q'_{v_\text{new}}$ from the newly added vertex. Instead of a costly recalculation of the quadratic error metric -- which would require re-rasterising the part of the mesh -- we estimate conservative bounds on the errors after the split depending on the type of vertex:
\paragraph{Adjacent vertices.}
For adjacent vertices of $e$, see $v_1$ and $v_3$ in the inset; we note that the split reduces the star, \ie $S'_v\subset S_v$ for these two vertices. Since the integrand of \cref{eqn:quadratic_error_metric} is non-negative, reducing the integration domain may not increase the value, \ie $q'_v\leq q_v$. Then again, even an ideal split can reduce the contribution of the two split faces at most to zero, \ie
\begin{align}
    q'_v\geq q_v-\sum_{f\in\Faces_e}Q_f(\vec{x}_v)
\end{align}
where $\Faces_e$ contains the faces adjacent to the edge $e$. We denote the range for $q'_v$ that we just derived as $\mathcal{Q}'_v$.
\paragraph{Opposite vertices.}
For the opposite vertices of $e$, see $v_2$ and $v_4$ in the inset; the split partitions the star into additional triangles but does not change the domain of the star. As such, we approximate $q'_v\approx q_v$ if $v$ is an opposite vertex. In other words, we assume that the opposite vertices have no influence on whether splitting an edge is beneficial or not.
\paragraph{Inserted vertex.}
The two triangles adjacent to $e$ become the star of the inserted vertex. We can use this to estimate the optimal split by finding
\begin{align}
    \vec{x}_\text{new}=\argmin_{\vec{x}\in e}\left(\sum_{f\in\Faces_e}Q_f(\vec{x})\right)\,.
\end{align}
We use the value at the optimum as an upper bound for $q'_{v_\text{new}}$ and $0$ as the lower bound, as before. We denote this interval with $\mathcal{Q}'_{v_\text{new}}$.
\par
We propose two ways to control the mesh resolution with our algorithm: by prescribing a target vertex count or a target error threshold $\tau$. For this error threshold, we define the scalar benefit score $\beta$ of splitting a given edge as
\begin{align}
    \beta_e:=\sum_{v\in\Vertices_e}\big(d(\tau,q_v)-d(\tau,\mathcal{Q}'_v)\big)-d(\tau,\mathcal{Q}'_\text{new}),
\end{align}
where $d(x,y)=|x-y|$, $d(x,\mathcal{Y})=\min_{y\in\mathcal{Y}}d(x,y)$ and $\Vertices_e$ contains the two endpoints of $e$. A split is considered to be beneficial if $\beta > 0$, \ie the split reduces the total absolute deviation of the quadratic error metric from the target $\tau$. This reduction of absolute deviation mimics the expected behaviour of the alignment discussed in the next section. By Gersho's conjecture \cite{Gersho:1979}, the alignment leads to a uniform distribution of the quadratic error metric in \cref{eqn:quadratic_error_metric} across all vertices.
\par
If a vertex target is provided, we set $\tau=0$, and the scalar benefit simplifies to
\begin{align}
    \beta_e=\sum_{v\in\Vertices_e}\sum_{f\in\Faces_e} Q_f(\vec{x}_v)\,,
\end{align}
\ie the more the adjacent faces contribute to the quadratic error metrics at the edge's endpoints, the more beneficial the split; our criterion becomes a greedy selection of edges. For additional details on how to calculate $Q_f$ from the normal maps alone and how the optimal split is determined, we refer to the supplementary material.
\par
Our algorithm processes edge splits in order from most to least beneficial. After a split, we update the benefits for all affected edges. The algorithm terminates either when no more beneficial splits remain or when the desired vertex count is reached.
\subsection{Vertex and edge alignment}
\label{sec:alignment}
Although our subdivision approach can reach the final target in a single step, doing so produces suboptimal results. While vertex and edge placement can be improved afterwards using alignment based on the quadratic error metrics \cite{Heep:2025}, applying this alignment after a full single-step subdivision is not ideal. Even though it improves the error metric, the vertices are placed in regions that would have been unnecessary if the mesh had been properly aligned earlier. Therefore, we use an iterative approach that alternates between subdivision and alignment. In each subdivision step, we move closer to the final vertex/quality target. We investigate the influence of alignment on the final surface quality in \cref{sec:ablations}.
\subsection{Full meshing pipeline}
We offer two ways to control the mesh resolution: by setting either a vertex target or a quality target. As discussed above, we do not want to add all the vertices at once. Instead, we spread the subdivision over $10$ iterations, each followed by alignment \cite{Heep:2025}. To limit the number of subdivisions at each intermediate step, we use a lower vertex target/higher error threshold than at the final step. We take the initial vertex count from the Conforming Delaunay Triangulation or the initial vertex average of $Q_v$ and exponentially approach the vertex/error target for subdivision over $10$ iterations.

\section{Evaluation}
\label{sec:evaluation}
We evaluate our method on a range of publicly available photometric stereo datasets and compare it to state-of-the-art normal integration methods.
\paragraph*{Datasets.} We use three datasets for our evaluations:
\begin{itemize}
    \item \textsc{DiLiGenT-MV} \cite{Li:2020}: Consists of $5$ objects with $20$ views each at a resolution of $612\times 512$.
    \item \textsc{LUCES} \cite{Mecca:2021}: Consists of $14$ objects from a single view at a resolution of $2048\times 1536$.
    \item Synthetic high-resolution images: Consists of $3$ objects rendered at resolution from $512\times 512$ to $8192\times 8192$.
\end{itemize}
\paragraph*{Baselines.} As pixel-based baselines, we use Surface from Gradient (SfG)~\cite{Xie:2014}, Inverse Plane Fitting (IPF)~\cite{Cao:2021}, as well as Bilateral Normal Integration (BNI)~\cite{Cao:2022} and ShadowPatch (SP)~\cite{Heep:2022}. 
For a fair comparison, discontinuous surface handling in the latter two methods is not used.
\paragraph*{Metrics.} Our main metric is Root Mean Square Error (RMSE). We follow common practice in normal integration and resolve the inherent scale ambiguity by \emph{rigidly} aligning the reconstructed depth maps with the ground-truth depth map. All reported RMSE values represent the residual error 
\begin{align}
    \min_{\mu}\frac{1}{|\Pixels|}\sum_{p\in\Pixels}
    \begin{cases}
        \left(\hat{z}_p-z_p+\mu\right)^2\,      &\text{orthographic}   \\
        \left(\hat{z}_p-\mu\cdot z_p\right)^2\, &\text{perspective}
    \end{cases}
    \label{eqn:aligned_rmse}
\end{align}
after this alignment to the ground truth $\hat{z}$.
\par
Using these datasets, baselines, and metrics, we evaluate our method’s runtime (\cref{sec:runtime}), accuracy (\cref{sec:quality}), and design choices (\cref{sec:ablations}). Further evaluations are in the supplementary material.
\subsection{Runtime and scaling}
\label{sec:runtime}
\begin{figure}
    \centering
    \includegraphics[width=\linewidth]{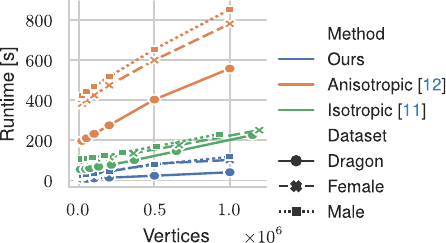}
    \vspace{-1.5em}
    \caption{Mesh generation: For a given vertex count, our method generates meshes substantially faster than previous approaches \cite{Heep:2024,Heep:2025}, with the advantage increasing at higher resolutions.}
    \label{fig:meshtime_vs_vertices}
\end{figure}
Following previous work \cite{Heep:2024, Heep:2025}, we evaluate the runtime and scaling properties of our proposed method on a range of synthetic datasets. 
\par
Firstly, we evaluate the reconstruction quality achieved within a certain runtime, see \cref{fig:rmse_vs_runtime}. For the pixel-based baseline \cite{Heep:2022, Cao:2022}, we measure the runtimes for integrating downsampled versions of the input normal maps. For the mesh-based methods, we use the full normal map resolution but either set varying vertex targets (for \cite{Heep:2025} and our method) or quality targets (for \cite{Heep:2024}, which does not allow direct control of the vertex count). Our method delivers better results in less time than the two previous mesh-based baselines \cite{Heep:2024, Heep:2025}. Furthermore, our method delivers results comparable to the pixel-based baselines \cite{Heep:2022, Cao:2022}, but with $\approx 95\%$ fewer vertices than foreground pixels and more than $10$ times faster.
\par
Secondly, we investigated how much our method spends on mesh generation compared to previous methods, see \cref{fig:meshtime_vs_vertices}. At all mesh resolutions, our method is faster than \cite{Heep:2024} and significantly faster than \cite{Heep:2025}. The runtime benefits of our mesh generation method increase with higher mesh resolution. We provide further theoretical and experimental evaluations of the runtime in the supplementary material.
\subsection{Benchmark evaluations}
\label{sec:quality}
\begin{figure*}
    \centering
    \begin{subfigure}[b]{.15\linewidth}
        \centering
        \includegraphics[width=\linewidth]{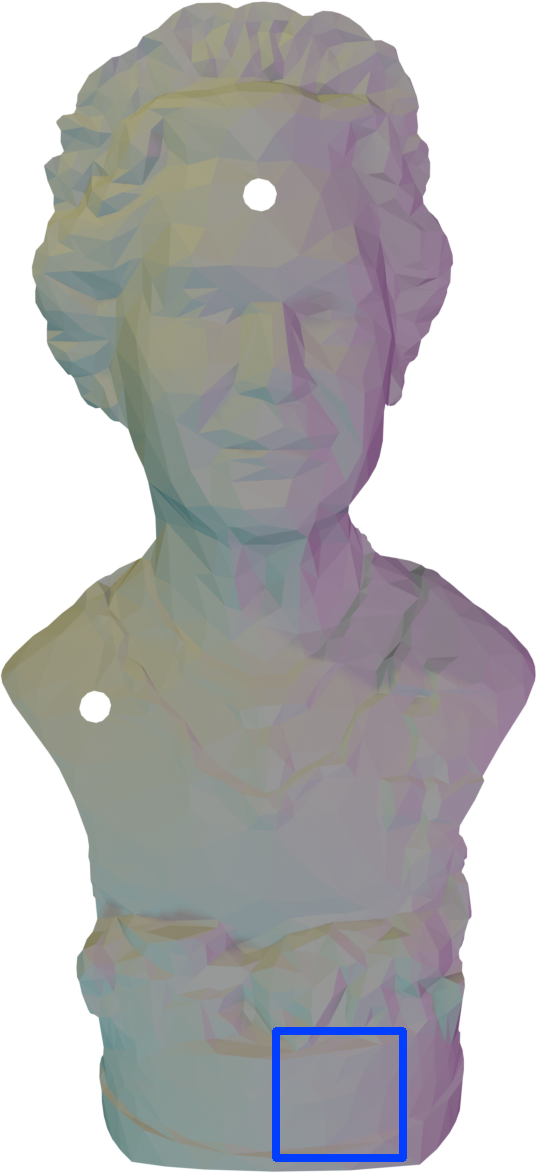}   \\
        \small{$\tau=2048$}
        \end{subfigure}
    \begin{subfigure}[b]{.15\linewidth}
        \centering
        \includegraphics[width=\linewidth]{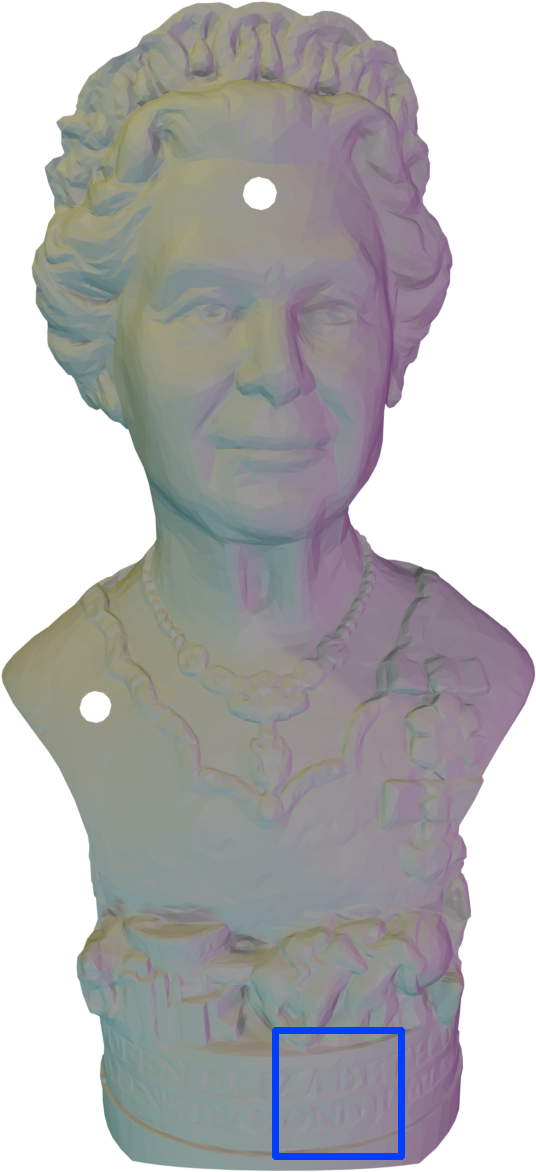} \\
        \small{$\tau=64$}
    \end{subfigure}
    \begin{subfigure}[b]{.15\linewidth}
        \centering
        \includegraphics[width=\linewidth]{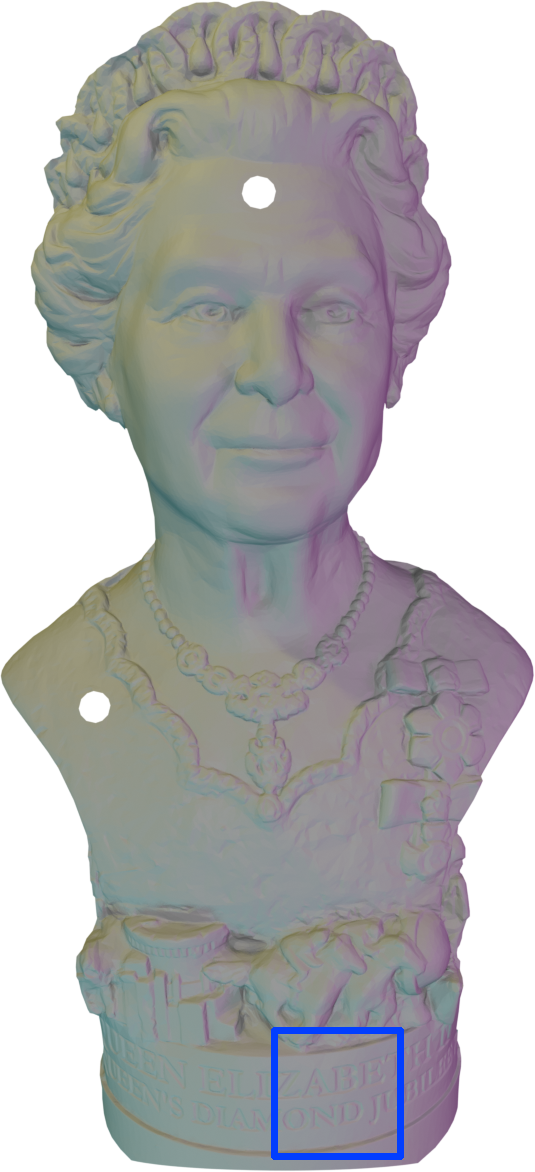}  \\
        \small{$\tau=2$}
    \end{subfigure}
    \begin{subfigure}[b]{.17\linewidth}
        \centering
        \includegraphics[width=\linewidth]{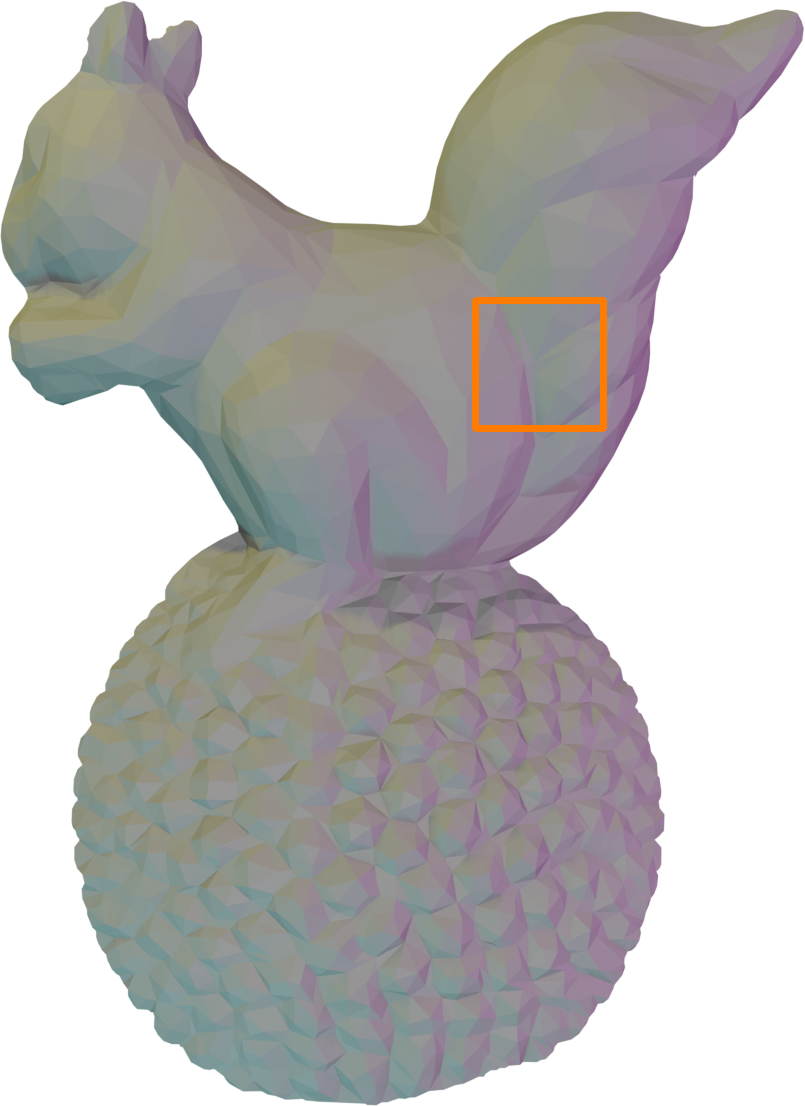}   \\
        \vspace{1mm}
        \includegraphics[width=.48\linewidth]{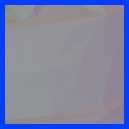}
        \includegraphics[width=.48\linewidth]{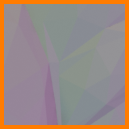} \\
        \small{$\tau=2048$}
    \end{subfigure}
    \begin{subfigure}[b]{.17\linewidth}
        \centering
        \includegraphics[width=\linewidth]{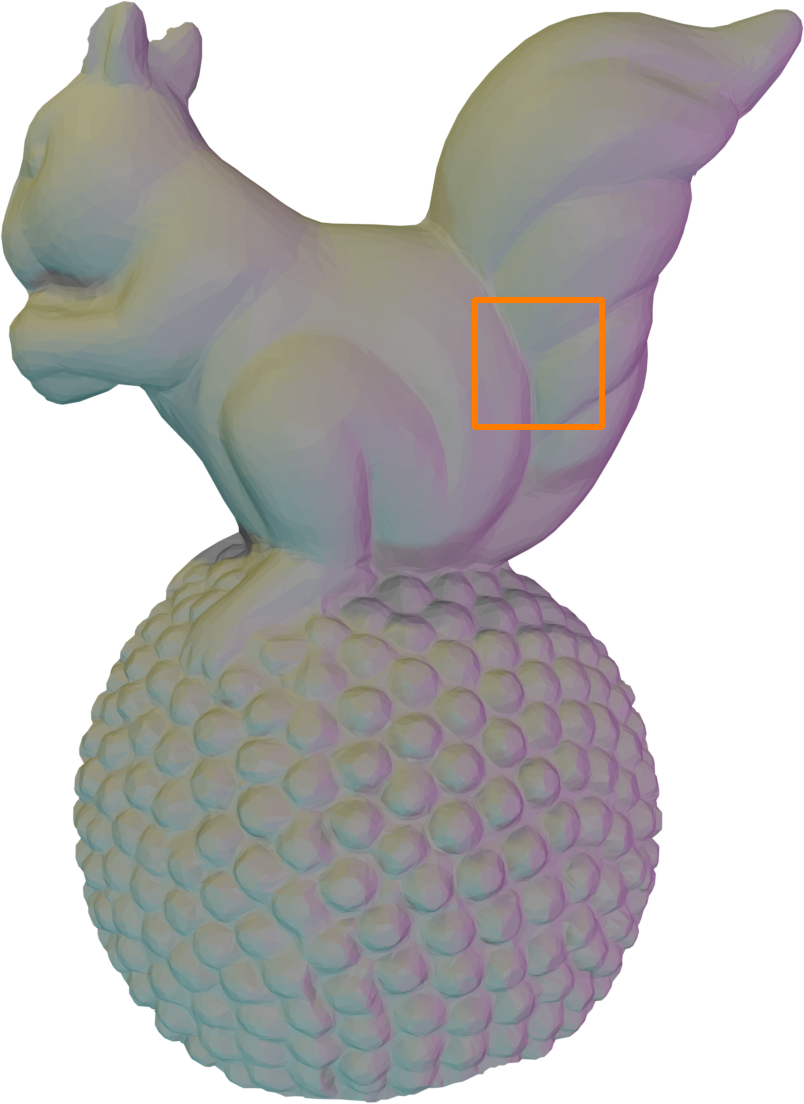} \\
        \vspace{1mm}
        \includegraphics[width=.48\linewidth]{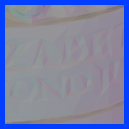}
        \includegraphics[width=.48\linewidth]{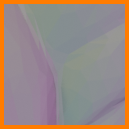} \\
        \small{$\tau=64$}
    \end{subfigure}
    \begin{subfigure}[b]{.17\linewidth}
        \centering
        \includegraphics[width=\linewidth]{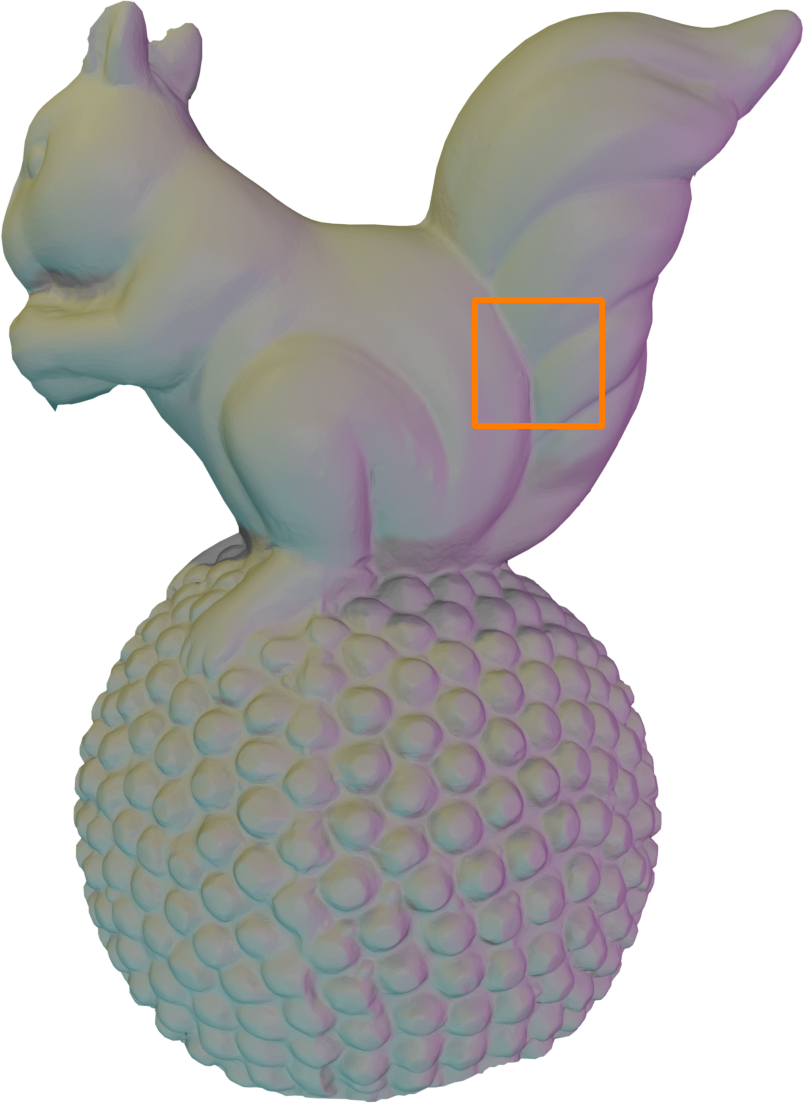}  \\
        \vspace{1mm}
        \includegraphics[width=.48\linewidth]{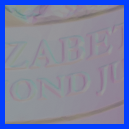}
        \includegraphics[width=.48\linewidth]{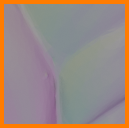} \\
        \small{$\tau=2$}
    \end{subfigure}
    \caption{Qualitative results from the LUCES dataset \cite{Mecca:2021}: The error threshold $\tau$ implicitly controls the mesh resolution. As intended, a higher threshold yields a coarser mesh. The lowest quality ($\tau=2048$) preserves the overall shape and rough features. At the highest quality ($\tau=2$), even fine details like the inscription at the bottom of the bust are reconstructed. Holes are part of the provided masks.}
    \label{fig:qualitative}
\end{figure*}
\begin{table*}
    \centering
    \textbf{\textsc{DiLiGenT-MV} \cite{Li:2020}} (RMSE [mm] $\downarrow$)
    \\
    \begin{tabular}{l|l|S[table-format=1.2]|S[table-format=1.2]|S[table-format=1.2]|S[table-format=1.2]||S[table-format=1.2]S[table-format=1.2]S[table-format=1.2]|S[table-format=1.2]S[table-format=1.2]S[table-format=1.2]|S[table-format=1.2]S[table-format=1.2]S[table-format=1.2]}
        \toprule
        &&  \multicolumn{4}{c||}{Pixel-based}   &   \multicolumn{9}{c}{Mesh-based} \\
        \midrule
        &&  SfG
        &   SP
        &   IPF
        &   BNI
        &   \multicolumn{3}{c|}{Isotropic~\cite{Heep:2024}}   
        &   \multicolumn{3}{c|}{Anisotropic~\cite{Heep:2025}}
        &   \multicolumn{3}{c}{\textbf{Ours}}    \\
        \midrule
        &   Dataset &   {\cite{Xie:2014}}   &   {\cite{Cao:2021}}   &   \cite{Cao:2022} &   \cite{Heep:2022}
        &   {low}   &   {mid}   &   {high}  &   {low}   &   {mid}   &   {high}  &   {low}   &   {mid}   &   {high}  \\ 
        \midrule
        \multirow{5}{*}{\rotatebox{90}{Orthographic}}
        &   \textsc{Bear}    &   3.36    &   {n/a}   &   \uline{2.97}    &   3.08    &   3.95    &   3.65    &   3.37    &   3.84    &   3.38    &   3.04    &   3.52 &   3.17 &   \sibf{2.90}  \\  %
        &   \textsc{Buddha}  &   6.85    &   {n/a}   &   6.74    &   6.86    &   7.74    &   7.54    &   7.33    &   6.86    &   6.68    &   \uline{6.61}    &   7.03 &   6.70 &   \sibf{6.47}  \\  %
        &   \textsc{Cow}     &   2.51    &   {n/a}   &   \uline{2.45}    &   2.51    &   3.42    &   3.12    &   2.96    &   3.07    &   2.85    &   2.74    &   2.91 &   2.63 &   \sibf{2.44}  \\  %
        &   \textsc{Pot2}    &   \sibf{5.02}    &   {n/a}   &   5.15    &   5.21    &   5.89    &   5.77    &   5.65    &   5.63    &   5.47    &   5.29    &   5.50 &   5.27 &   \uline{5.11}  \\  %
        &   \textsc{Reading} &   \sibf{6.05}    &   {n/a}   &   6.34    &   6.40    &   7.08    &   6.93    &   6.83    &   6.82    &   6.67    &   6.50    &   6.71 &   6.45 &   \uline{6.24}  \\  %
        \midrule
        \multirow{5}{*}{\rotatebox{90}{Perspective}}
        &   \textsc{Bear}    &   {n/a}   &   3.05    &   2.91    &   2.97    &   3.94    &   3.72    &   3.47    &   3.69    &   3.22    &   \uline{2.90}    &   3.35 &   3.01 &   \sibf{2.79}  \\  %
        &   \textsc{Buddha}  &   {n/a}   &   \uline{6.60}    &   6.75    &   6.86    &   7.74    &   7.53    &   7.40    &   6.83    &   6.68    &   6.62    &   6.96 &   6.67 &   \sibf{6.45}  \\  %
        &   \textsc{Cow}     &   {n/a}   &   2.51    &   \uline{2.35}    &   2.40    &   3.49    &   3.24    &   3.07    &   2.97    &   2.77    &   2.63    &   2.82 &   2.53 &   \sibf{2.29}  \\  %
        &   \textsc{Pot2}    &   {n/a}   &   5.23    &   \uline{4.99}    &   5.05    &   6.04    &   5.86    &   5.76    &   5.48    &   5.32    &   5.16    &   5.76 &   5.08 &   \sibf{4.92}  \\  %
        &   \textsc{Reading} &   {n/a}   &   6.29    &   \uline{6.28}    &   6.34    &   7.19    &   6.94    &   6.85    &   6.74    &   6.52    &   6.45    &   6.63 &   6.36 &   \sibf{6.17}  \\  %
        \bottomrule
    \end{tabular}
    \caption{Average RMSE over all $20$ views of \textsc{DiLiGenT-MV}: The pixel-based methods \cite{Xie:2014,Cao:2022,Heep:2022} serve as reference. For the mesh-based methods, we use the 'low', 'mid', and 'high' settings reported in \cite{Heep:2024} and match the number of vertices for \cite{Heep:2025} and our method.}
    \label{tab:quantitative_diligent}
\end{table*}
We compare the RMSE of our method against both previous pixel- and mesh-based methods. The results for the DiLiGenT-MV dataset \cite{Li:2020} can be found in \cref{tab:quantitative_diligent}. For a fair comparison among the mesh-based methods, we first generate isotropic meshes using the 'low', 'mid', and 'high' quality settings reported in \cite{Heep:2024}, since this method does not allow direct control over the vertex count. For \cite{Heep:2025} and our method, we then generate meshes with a matching vertex number. The baselines \cite{Heep:2022} and \cite{Xie:2014} provide implementations of the perspective and orthographic projections, respectively. The numbers in \cref{tab:quantitative_diligent} are averages over all $20$ views of DiLiGenT-MV \cite{Li:2020}. At the highest quality setting, our proposed method consistently outperforms the mesh-based baselines. We even achieve reconstruction accuracy comparable to or higher than that of the pixel-based baselines. At the same time, the 'high' quality meshes have typically $90\%$ fewer vertices than foreground pixels. 
\par
In addition to controlling mesh resolution directly by the number of vertices, our method also allows indirect control via an error threshold. We picked threshold values $\tau\in\{2, 64, 2048\}$. 
The results on the LUCES dataset \cite{Mecca:2021} are listed in \cref{tab:quantitative_luces} and visualised in \cref{fig:qualitative}. We report results only for the perspective projection, since all objects in LUCES are very close to the camera. As before, at the highest-quality setting ($\tau=2$), our method achieves results very close to the pixel-based baseline \cite{Heep:2022}. Furthermore, the results show that the error threshold $\tau$ effectively controls reconstruction quality.
\begin{table}
    \centering
    \textbf{\textsc{LUCES} \cite{Mecca:2021}} (RMSE [mm] $\downarrow$)
    \\
    \resizebox{\linewidth}{!}{%
    \begin{tabular}{l|S[table-format=1.2]||S[table-format=1.2]S[table-format=1.2]S[table-format=1.2]|S[table-format=1.2]S[table-format=1.2]S[table-format=1.2]}
        \toprule
        &   \multicolumn{1}{c||}{SP} 
        &   \multicolumn{3}{c|}{{Anisotropic \cite{Heep:2025}}}
        &   \multicolumn{3}{c}{\textbf{Ours}}    \\
        \midrule
        Dataset  &  \multicolumn{1}{c||}{\cite{Heep:2022}} & \multicolumn{1}{c}{$2$} & \multicolumn{1}{c}{$2^6$} & \multicolumn{1}{c|}{$2^{11}$} & \multicolumn{1}{c}{$2$} & \multicolumn{1}{c}{$2^6$} & \multicolumn{1}{c}{$2^{11}$}   \\
        \midrule
            \textsc{Ball}       &       \sibf{0.40}    &       0.47    &       0.54    &       0.58    &       \uline{0.46}    &       0.53    &       0.60    \\
            \textsc{Bell}       &       \uline{0.30}    &       0.39    &       0.54    &       0.74    &       \sibf{0.29}    &       0.37    &       0.61    \\
            \textsc{Bowl}       &       \sibf{0.08}    &       0.11    &       0.14    &       0.21    &       0.10    &       0.14    &       0.21    \\
            \textsc{Buddha}     &       3.46    &       3.59    &       3.50    &       \sibf{3.32}    &       \uline{3.37}    &       3.43    &       3.47    \\
            \textsc{Bunny}      &       \sibf{3.38}    &       3.67    &       3.84    &       3.99    &       3.53    &       3.69    &       4.05    \\
            \textsc{Cup}        &       \sibf{0.01}    &      \sibf{0.01} &   \uline{0.04} &   0.07 &      \sibf{0.01}  &   \uline{0.04}  &   0.12    \\
            \textsc{Die}        &       \sibf{1.62}    &       2.77    &       2.99    &       2.93    &       \uline{1.64}    &       1.87    &       2.67    \\
            \textsc{Hippo}      &       \sibf{2.73}    &       2.85    &       2.92    &       3.01    &       \uline{2.81}    &       2.92    &       3.11    \\
            \textsc{House}      &       11.08   &       11.31 &    11.47 &  11.39 &       \sibf{10.84}  &  \uline{11.03}  &   11.39   \\
            \textsc{Jar}        &       0.50    &       \uline{0.45}    &       \sibf{0.42}    &       0.48    &       0.53    &       0.57    &       0.66    \\
            \textsc{Owl}        &       \sibf{4.89}    &       5.34    &       5.60    &       6.03    &       \uline{5.28}    &       5.59    &       6.00    \\
            \textsc{Queen}      &       \sibf{3.74}    &       4.06    &       4.14    &       5.00    &       \uline{3.87}    &       4.18    &       4.73    \\
            \textsc{Squirrel}   &       \sibf{1.91}    &       2.04    &       2.25    &       2.71    &       \uline{2.00}    &       2.20    &       2.74    \\
            \textsc{Tool}       &       \sibf{0.91}    &       \uline{0.98}    &       0.98    &       1.03    &       0.98    &       0.99    &       1.04    \\
        \bottomrule
    \end{tabular}
    }
    \caption{RMSE in mm for objects from the LUCES dataset \cite{Mecca:2021} using the perspective projection: We control the vertex density of our method by setting $\tau\in\{2,64,2048\}$. The results from \cite{Heep:2025} are generated by matching the vertex count from our method.}
    \label{tab:quantitative_luces}
\end{table}
\subsection{Ablation studies}
\label{sec:ablations}
\begin{figure*}
    \centering
    \begin{subfigure}{.32\linewidth}
        \centering
        Subdivision
        \\
        \vspace{2mm}
        \includegraphics[trim={130 0 130 0}, clip, width=\linewidth]{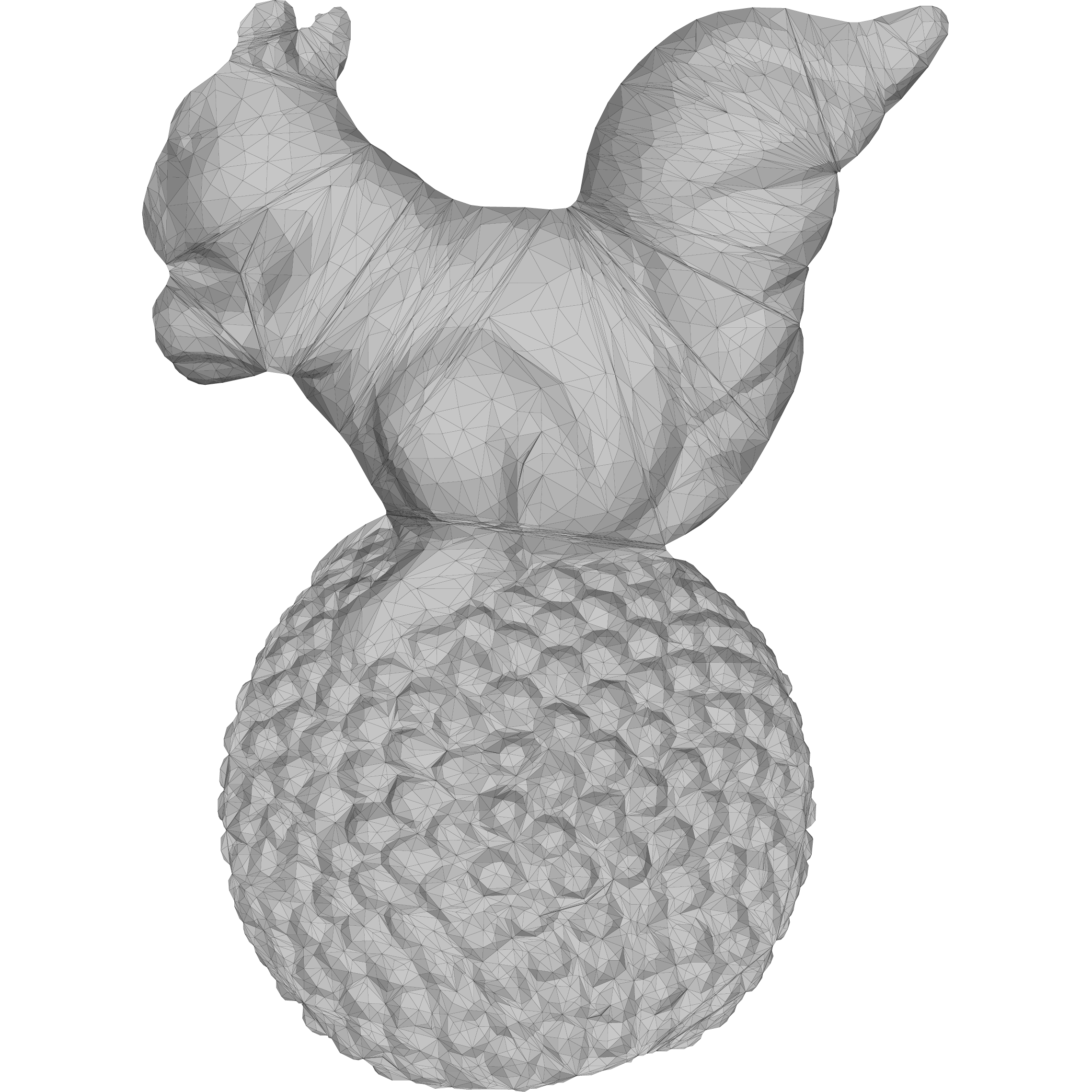}
        \subcaption{$2.62\,\text{mm}$}%
        \label{fig:subdivision_only}
    \end{subfigure}
    \begin{subfigure}{.32\linewidth}
        \centering
        Subdivision + Alignment
        \\
        \vspace{2mm}
        \includegraphics[trim={130 0 130 0}, clip, width=\linewidth]{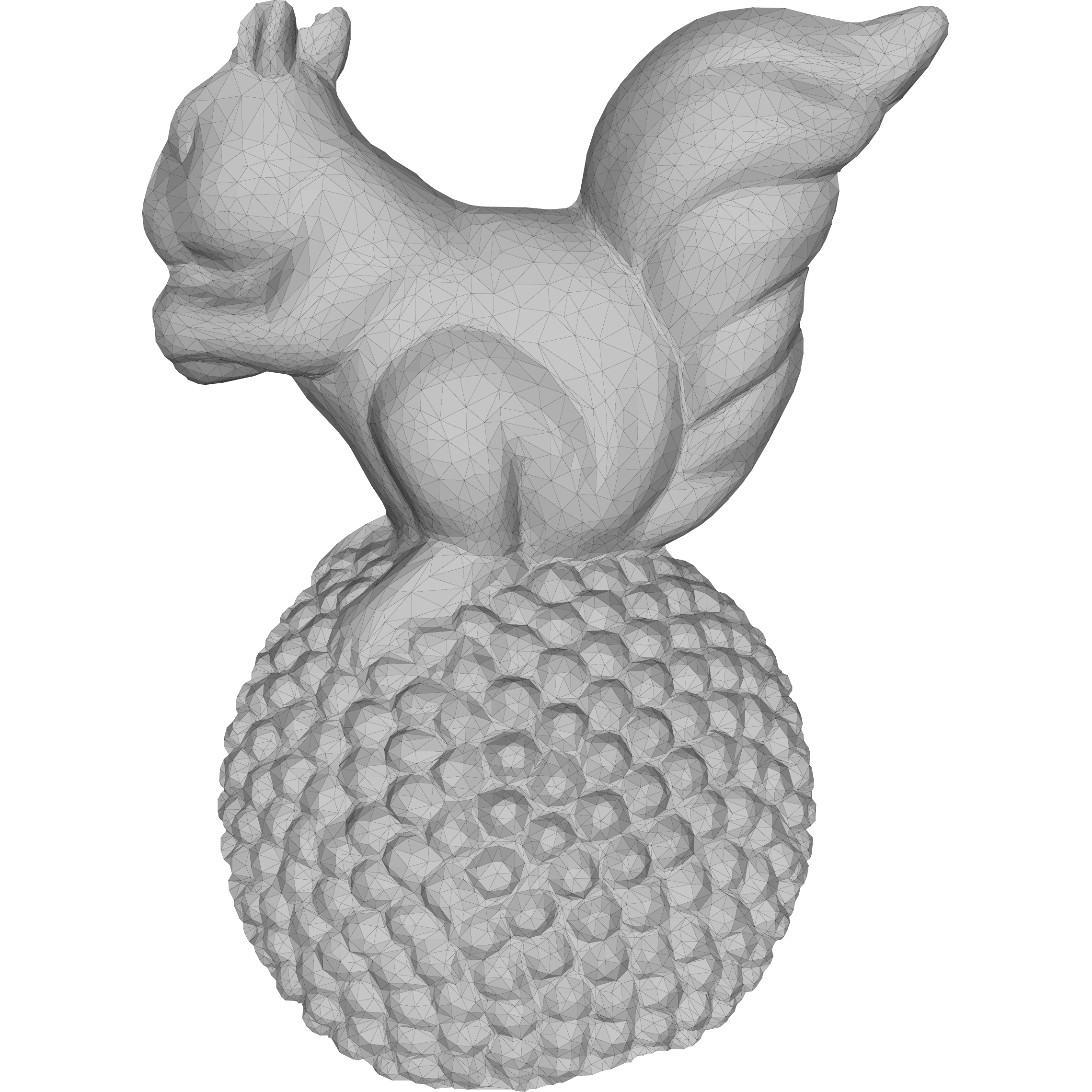}
        \subcaption{$2.32\,\text{mm}$}%
        \label{fig:subdivion_alignment}
    \end{subfigure}
    \begin{subfigure}{.32\linewidth}
        \centering
        \textbf{Ours}
        \\
        \vspace{2mm}
        \includegraphics[trim={130 0 130 0}, clip, width=\linewidth]{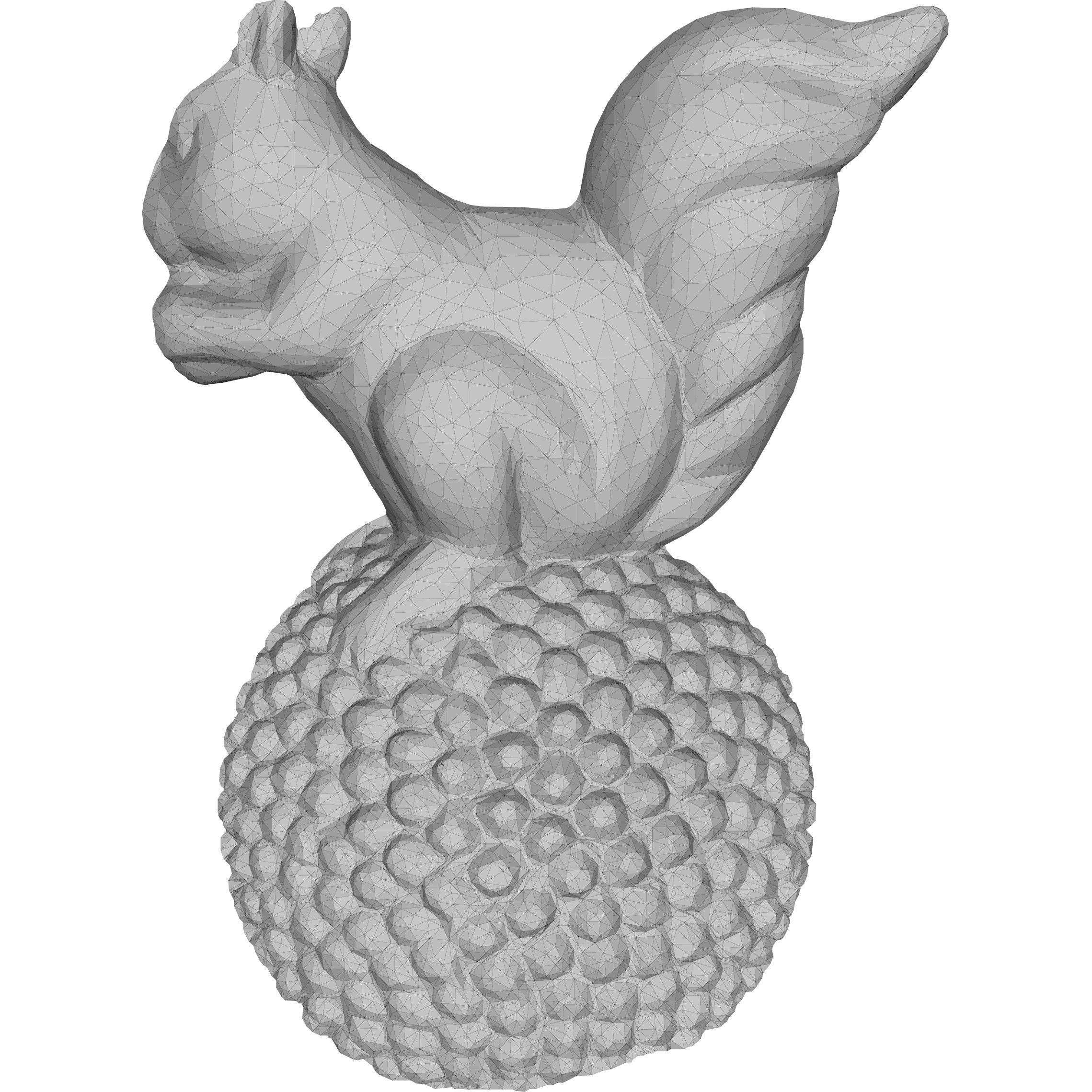}
        \subcaption{$\mathbf{2.27\,\text{mm}}$}%
        \label{fig:full_pipeline}
    \end{subfigure}
    \caption{Ablation of the subdivision strategy: Direct subdivision to target resolution (\emph{left}) leaves CDT artefacts. Post-alignment (\emph{middle}) corrects these, while our interleaved subdivision and alignment (\emph{right}) yields the most faithful surface.
    All meshes have $5000$ vertices.}
    \label{fig:ablation_algorithm}
\end{figure*}
To investigate the influence of alignment on our subdivision pipeline, we compare the results of our method to two alternative subdivision strategies: (a) subdivision to the final resolution in a single iteration and (b) subdivision to the final resolution in a single iteration followed by alignment \cite{Heep:2025}. For this, we applied all three strategies to the \textsc{Squirrel} from the LUCES dataset  \cite{Mecca:2021}.
The results are depicted in \cref{fig:ablation_algorithm}. For the single-iteration strategy without alignment, visible artefacts from the initial Conforming Delaunay Triangulation remain, see \cref{fig:subdivision_only}. While subsequent alignment removes these artefacts (see \cref{fig:subdivion_alignment}), only our full pipeline achieves the lowest RMSE \cref{fig:full_pipeline}.

\section{Limitations and future work}
As is common with single-view reconstruction techniques, normal integration is subject to inherent scale ambiguity in the final geometry. A promising avenue for future research is to integrate our approach with multi-view reconstruction frameworks, which could effectively address this constraint.
\par
Additionally, the current methodology is tailored to continuous surfaces. Incorporating discontinuities into mesh-based integration is challenging, primarily because aligning edges with these geometric boundaries is difficult. 
Still, our method achieves some alignment, since depth discontinuities in the normal map resemble ridges and furrows.
\section{Conclusion}
\label{sec:conclusion}
We have presented a framework for generating adaptive triangle meshes for photometric stereo normal integration. Unlike prior decimation-based techniques, our coarse-to-fine scheme inserts vertices only where required, using solely surface normals to construct the mesh prior to integration. This drastically accelerates mesh generation, yielding overall runtimes significantly faster than existing pixel- and mesh-based approaches while matching the accuracy of pixel-based methods and outperforming mesh baselines. Our approach represents an important step toward scalable normal integration for high-resolution cameras.

\FloatBarrier
\section*{Acknowledgements}
The "David Head" by \href{https://skfb.ly/oKvzW}{1d\_inc} was licensed under CC BY 4.0. This work is supported by ERC starting grant Harmony (no. 101160648).

{
    \small
    \bibliographystyle{ieeenat_fullname}
    \bibliography{main}
}

\end{document}